\documentclass[10pt,twocolumn,letterpaper]{article}

\usepackage{cvpr}

\definecolor{cvprblue}{rgb}{0.21,0.49,0.74}
\usepackage[pagebackref,breaklinks,colorlinks,allcolors=cvprblue]{hyperref}
\usepackage{cuted}

\title{\vspace{-2em}DisCoMesh: Efficient and Flexible Artist Mesh Generation via Sparse Computation powered Discrete Diffusion}
\renewcommand{\thetitle}{DisCoMesh: Efficient and Flexible Artist Mesh Generation via Sparse Computation powered Discrete Diffusion}

\author{
Kaixu Chen\textsuperscript{1,2} \quad
Xinyu Lian\textsuperscript{3,2} \quad
Weipeng Zhong\textsuperscript{4,2} \quad
Li Luo\textsuperscript{5} \\[3pt]
Bo Dai\textsuperscript{5} \quad
Feng Zhao\textsuperscript{1,\textdagger} \quad
Zhaoyang Lyu\textsuperscript{2,\textdagger} \\[6pt]
{\normalsize
\textsuperscript{1}University of Science and Technology of China \quad
\textsuperscript{2}Shanghai Artificial Intelligence Laboratory
} \\[2pt]
{\normalsize
\textsuperscript{3}Fudan University \quad
\textsuperscript{4}Shanghai Jiao Tong University \quad
\textsuperscript{5}The University of Hong Kong
} \\[4pt]
{\ttfamily\small
chenkaixu.me@outlook.com\enspace
doubledaibo@gmail.com\enspace
fzhao956@ustc.edu.cn\enspace
lvzhaoyang@pjlab.org.cn
} \\[3pt]
{\small \textsuperscript{\textdagger}Corresponding authors.} \\
{\normalsize \textbf{Project page:}
\url{https://moondok.github.io/research/projects/DisCoMesh/}}
}

\begin{document}

\maketitle

\begin{strip}
  \centering
  \begin{minipage}{\textwidth}
    \centering
    \vspace{-2.7em}
    \includegraphics[width=\linewidth]{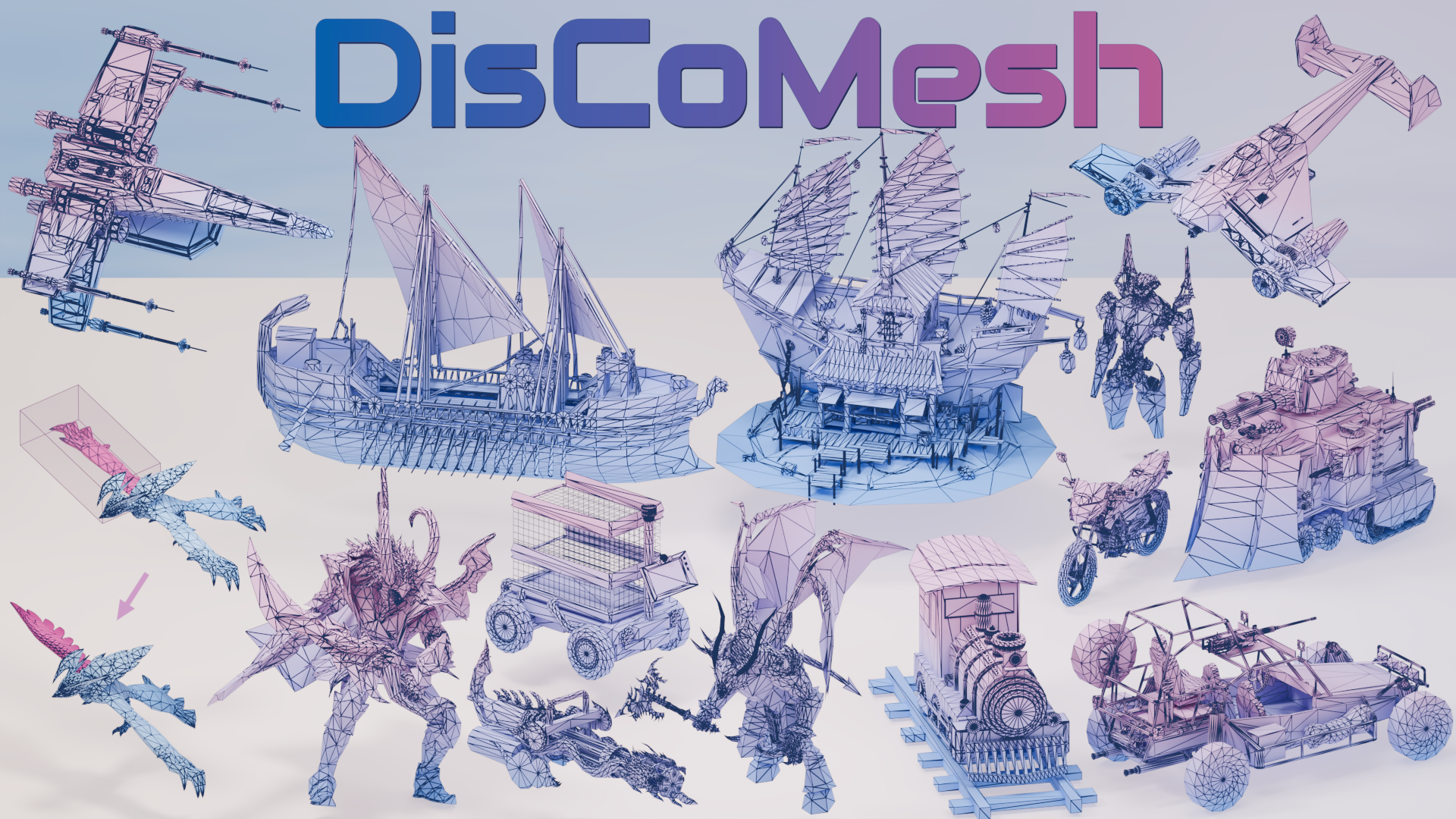}
    \captionof{figure}{\textbf{Artist-mesh generation and part-level editing with DisCoMesh.} DisCoMesh simultaneously generates semantic parts, producing diverse artist meshes with intricate geometry, clean topology, and inter-part coherence. The eagle on the left illustrates part-level editing: the wing highlighted in pink is regenerated while the geometry and topology of the remaining mesh are preserved.}
    \label{fig:teaser}
  \end{minipage}
\end{strip}

\begin{abstract}
\vspace{-2em}

Meshes used in games and interactive 3D applications require not only accurate geometry, but also clean topology, fine details, and editable semantic parts. However, existing generative methods struggle to produce such assets within a practical computational budget. Motivated by the lack of clear sequential dependencies among semantic parts, we introduce DisCoMesh, a discrete diffusion framework that models artist meshes as sets of parts coupled by sparse global relationships. Each part is canonicalized to utilize the full coordinate vocabulary, preserving fine-grained geometry across scales. A shared discrete diffusion model then denoises all parts simultaneously, removing the need for an artificial part-generation order. To coordinate simultaneous part generation, we introduce a global interaction module that integrates part placement and global geometric context with sparse token-level communication across parts, maintaining coherent connections and spatial relationships. This part-wise formulation enables flexible control over parts, supporting selective part regeneration while preserving the rest of the mesh. Experiments demonstrate that DisCoMesh outperforms existing methods in generation quality, maintains competitive inference speed, and supports diverse downstream applications.

\end{abstract}

\section{Introduction}
\label{sec:intro}

Meshes are fundamental assets in games, animation, and
interactive 3D applications, where artist-created meshes
are valued for their fine-grained geometric details,
carefully designed topology, and semantically meaningful parts.
Automatically generating such meshes remains challenging.

\begin{figure}
    \centering
    \includegraphics[width=\linewidth]{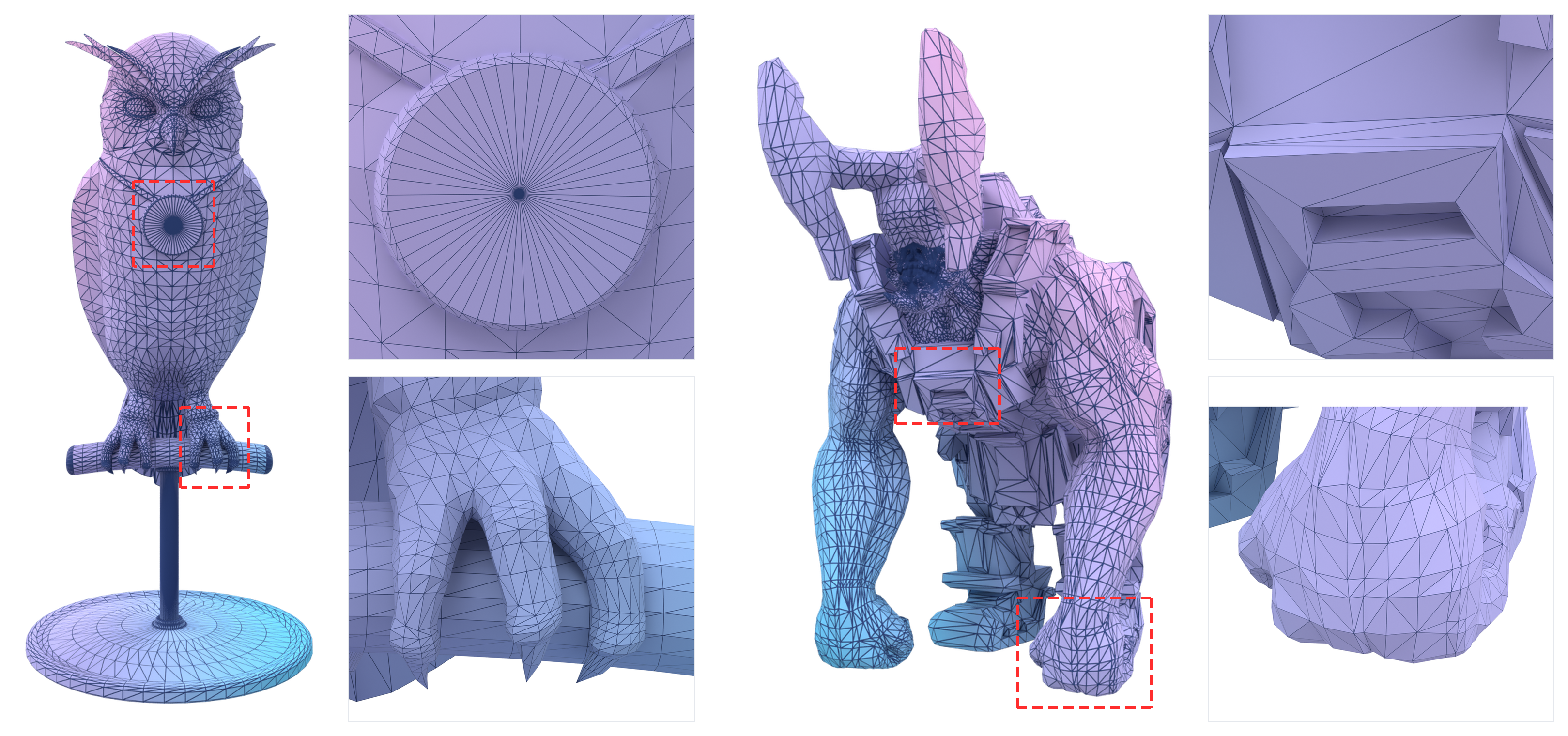}
    \caption{
        Variation in local triangulation patterns within artist meshes.
        The owl (left) and armored gorilla (right) exhibit distinct
        triangulation patterns across different regions.
        Red dashed boxes indicate the regions shown in the close-ups.
    }
    \vspace{-2em}
    \label{fig:local_triangulation_patterns}
\end{figure}

Multi-part artist meshes consist of semantic parts that vary markedly in scale, geometry, and local topology. As shown in Fig.~\ref{fig:local_triangulation_patterns}, the owl's circular chest ornament exhibits radial triangulation while the triangles in its feet follow slender toes; similarly, the armored gorilla's chest panel features nested rectangular contours while those on its fist follow the rounded knuckles. Preserving such fine-grained geometry and part-specific topology calls for dedicated local modeling. Meanwhile, unlike left-to-right language modeling, semantic parts exhibit no clear ordering dependency, while requiring global structural coherence. We therefore view a multi-part artist mesh as a collection of locally intricate parts coupled by sparse global relationships, rather than a single global sequence or an ordered sequence of parts.

Most existing methods adopt holistic representations, spanning autoregressive~\cite{siddiqui_meshgpt_2024,chen2025meshanything,chen2025meshanythingv2,weng2025scaling,hao2024meshtron,zhao2025deepmesh,wang2025nautilus,Lin_2026_CVPR,songtopology,lionar2025treemeshgpt,zhang2026pixarmesh,tang2024edgerunner,chen2024meshxl,Xu2026meshweaver,nash2020polygen}, discrete diffusion~\cite{alliegro2023polydiff,song2025tssr}, and continuous flow~\cite{li2026meshflow,zhao2026lato,long2026lato2factorized3dmesh} models. Although parallel diffusion and flow models alleviate sequential bottlenecks, global-frame quantization limits the effective resolution of small parts, while holistic modeling overlooks part-specific topology. To capture local detail, part-wise methods model individual parts separately, such as MeshMosaic~\cite{xu2026meshmosaic} via autoregressive assembly and PartDiffuser~\cite{yang2026partdiffuser} via semi-autoregressive diffusion with within-part parallel denoising. However, both condition each part on previously generated ones—an artificial ordering that conflicts with the order-free nature of semantic parts, limits cross-part parallelism, and restricts flexible part-level editing.

Motivated by these characteristics of multi-part meshes, we introduce DisCoMesh, a part-aware discrete diffusion framework that simultaneously denoises all semantic parts without a predefined generation order while maintaining global mesh coherence. Each part is denoised in its own canonical coordinate system under the guidance of its corresponding point cloud. This local representation makes full use of the coordinate vocabulary, allowing even geometrically small parts to retain fine-grained structures.

While part-local denoising captures the topology and geometry
of individual parts, maintaining coherence across parts
requires global geometric context and direct inter-part
communication.
We therefore introduce the Global Interaction Module (GIM)
to coordinate part generation through global geometric
conditioning and sparse inter-part attention.
For efficient cross-part communication, the sparse attention
combines compressed summaries of all other parts with
uncompressed tokens from small sets of content-relevant
parts and spatial neighbors.
This gives each part access to object-wide context and
fine-grained information from selected parts, enabling
coherent inter-part generation without dense attention
over all mesh tokens.

The part-wise formulation naturally supports flexible control
by maintaining a separate denoising state for each semantic part.
This allows the same model to selectively regenerate target
parts while preserving the geometry and topology of the
remaining mesh.
Building on this capability, we present an agentic part-level
editing workflow that enables localized regeneration of
selected semantic parts based on text or image guidance.
The same part-wise representation also supports downstream
applications such as local level-of-detail control and
part composition across different source objects.

To summarize, our main contributions are as follows:
    \begin{itemize}

    \item  We introduce DisCoMesh, a discrete diffusion framework that generates multi-part artist meshes through simultaneous part-wise denoising. With each part represented in its own canonical coordinate system, it preserves fine-grained geometry and part-specific topology.

\item We propose the Global Interaction Module (GIM) to
coordinate generation via global geometric
conditioning and sparse inter-part communication, maintaining
inter-part coherence without dense attention over all mesh tokens.

\item We demonstrate DisCoMesh's favorable balance between
generation quality and inference efficiency across different
face-count ranges, as well as its flexibility through an
agentic part-level editing workflow and diverse downstream
applications.
    \end{itemize}

\section{Related Work}
  \label{sec:related_work}

\subsection{Artist-Mesh Generation}

Artist-mesh generation has advanced with autoregressive models
that learn vertex distributions and connectivity directly
from artist-created meshes~\cite{siddiqui_meshgpt_2024,
chen2025meshanything,chen2024meshxl}.
Subsequent advances in tokenization and architecture improve
scalability and structural modeling~\cite{chen2025meshanythingv2,
weng2025scaling,hao2024meshtron,
lionar2025treemeshgpt,wang2025nautilus,zhao2025deepmesh,songtopology,
Lin_2026_CVPR}.
Other approaches introduce parallelism through decoupled
connectivity prediction~\cite{kim2026fastmesh},
continuous latent flow~\cite{li2026meshflow,zhao2026lato,long2026lato2factorized3dmesh,wang2026nexus,wang2026polyflowcontinuoustopologyembedding},
and discrete mesh denoising~\cite{alliegro2023polydiff,
song2025tssr,yang2026partdiffuser}.

\subsection{Discrete Diffusion Models}

Discrete diffusion models support parallel generation of
categorical data through iterative
denoising~\cite{austin2021d3pm,lou2024sedd}.
Masked formulations recover masked tokens using bidirectional
context~\cite{shi2024md4,sahoo2024mdlm,nie2025llada}, with blockwise
extensions combining parallel denoising within blocks
and autoregressive dependencies across
blocks~\cite{arriola2025block}.
For mesh generation, these models have been adapted to
hybrid masked-token prediction and
refinement~\cite{song2025tssr}
and denoising within parts~\cite{yang2026partdiffuser}.

\subsection{Part-Aware 3D Generation}

Part-aware approaches model 3D objects as compositions of
individual parts~\cite{lin2025partcrafter,
tang2024partpacker,chen2025autopartgen,He_2026_unipart,liao2026megaparts,Chen_2025_partgen,zhu2026cubepart}.
FullPart~\cite{ding2026fullpart} further improves local
geometric resolution.
However, these approaches do not directly model
artist-designed face connectivity. For artist meshes, MeshMosaic~\cite{xu2026meshmosaic}
assembles local patches autoregressively, while
PartDiffuser~\cite{yang2026partdiffuser} performs parallel
denoising within parts but retains sequential generation
across parts.
DisCoMesh simultaneously denoises independently quantized
part sequences, using part-local modeling and sparse
inter-part communication to preserve local topology
and inter-part coherence.

\section{Preliminaries}

\paragraph{Discrete Mesh Representation.}
Given a triangular mesh $\mathcal{M}=(\mathcal{V},\mathcal{F})$
with $F$ faces, we follow
Meshtron~\cite{hao2024meshtron}
to quantize vertex coordinates and order all vertices
lexicographically by $(y,z,x)$, where $y$ denotes the vertical axis.
We cyclically rotate each face's vertices to place the smallest
first, preserving winding, then sort faces lexicographically
by their vertex tuples.
Let $\mathcal{A}$ be the coordinate-token vocabulary.
We serialize each vertex into three coordinate tokens
and concatenate them in face order:
\begin{equation}
\begin{aligned}
\hat{\mathbf v}_{i,j}
&=
(\hat v_{i,j}^{y},\hat v_{i,j}^{z},\hat v_{i,j}^{x})
\in\mathcal{A}^{3}, \\
\mathbf{x}
&=
\bigl[
\hat{\mathbf v}_{1,1},
\hat{\mathbf v}_{1,2},
\hat{\mathbf v}_{1,3},
\ldots,
\hat{\mathbf v}_{F,3}
\bigr]
\in\mathcal{A}^{9F}.
\end{aligned}
\end{equation}
Here, $i$ indexes the ordered faces, and $j\in\{1,2,3\}$
indexes the vertices within each face.

\paragraph{Discrete Diffusion Modeling.}
Given a clean mesh sequence $\mathbf{x}$, we construct
a corrupted state $\mathbf{x}_t$ by independently retaining
each token with probability $\alpha_t$ or replacing it with
a sample from a noise distribution
$\nu$~\cite{austin2021d3pm}.
The token-wise corruption distribution is
\begin{equation}
\begin{aligned}
q_{\nu}(x_{t,n}\mid x_n)
&=
\alpha_t\,\delta_{x_n}(x_{t,n})
+
(1-\alpha_t)\,\nu(x_{t,n}), \\
\delta_x(y)
&=
\mathbf{1}[y=x].
\end{aligned}
\end{equation}

We consider two noise distributions.
\emph{Mask noise} replaces selected tokens with a dedicated
\texttt{[MASK]} token, explicitly indicating which tokens
are missing.
\emph{Uniform noise} instead replaces selected tokens with
tokens sampled uniformly from the coordinate-token vocabulary
$\mathcal{A}$, yielding a mask-free noisy sequence.

Given the corrupted state $\mathbf{x}_t$, the denoising model
predicts clean-token distributions conditioned on the time
$t$ and target geometry $\mathbf{c}$, and is trained using
cross-entropy:
\begin{equation}
\mathcal{L}_{\nu}
=
\mathbb{E}_{\mathbf{x},\mathbf{c},t,\mathbf{x}_t}
\left[
\operatorname{CE}\!\left(
p_{\theta}(\cdot\mid\mathbf{x}_t,t,\mathbf{c}),
\mathbf{x}
\right)
\right].
\end{equation}

\begin{figure*}[t]
     \centering
     \includegraphics[width=\textwidth]{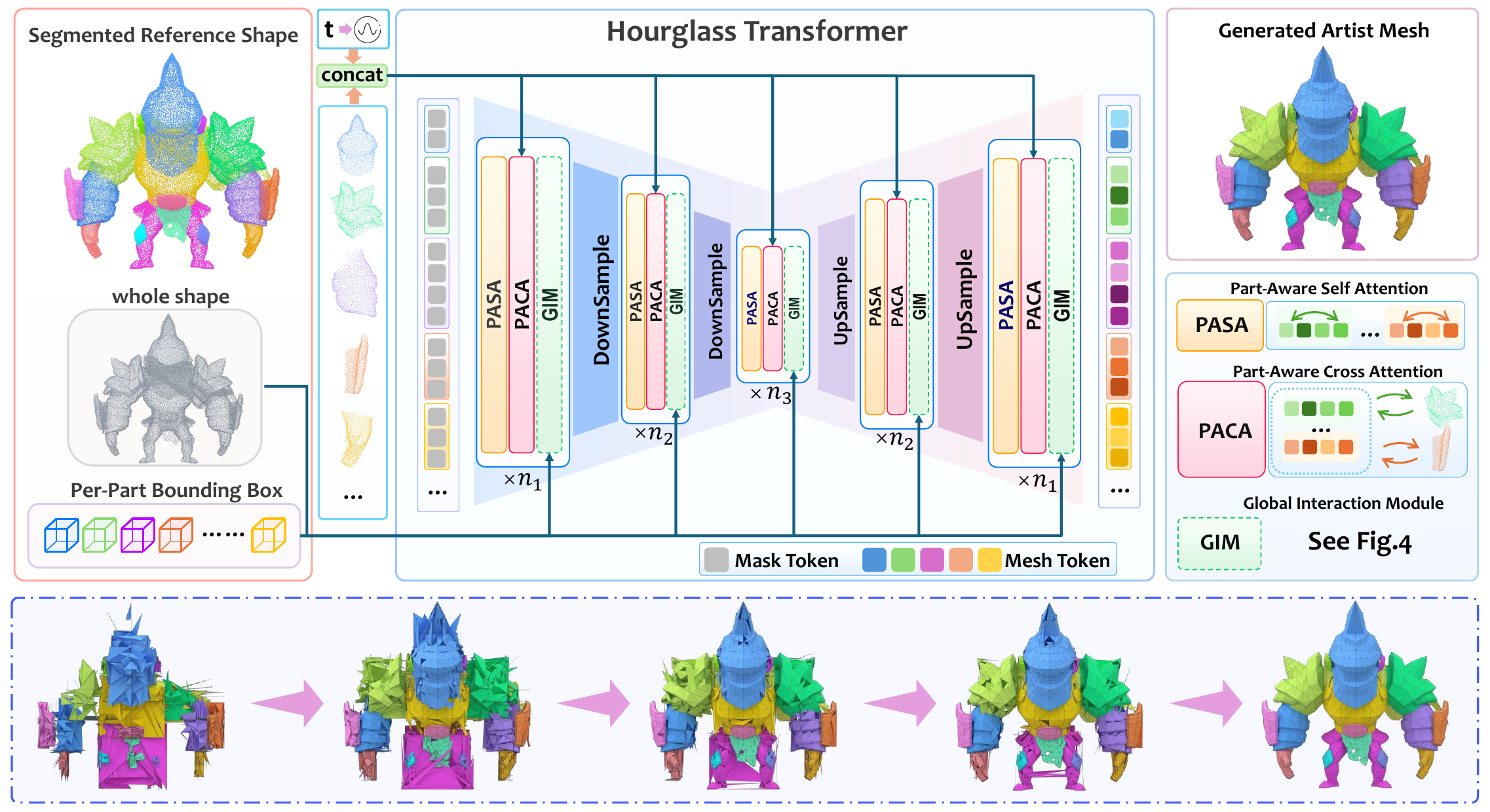}

     \caption{
\textbf{Overview of DisCoMesh.}
A shared Hourglass Transformer simultaneously denoises part sequences.
Part-aware self-attention (PASA) captures within-part dependencies,
while part-aware cross-attention (PACA) conditions each part on its
canonicalized point cloud.
The Global Interaction Module (GIM) combines bounding-box and global
point-cloud conditioning with sparse inter-part communication.
The bottom row shows the simultaneous denoising process across parts.
}

\label{fig:method_overview}
\end{figure*}

\vspace{-1em}
\section{DisCoMesh}
\label{sec:method}
DisCoMesh generates artist meshes through simultaneous discrete diffusion over semantic parts.
Each part is independently quantized in its canonical coordinate system using 1024 quantization levels per axis, while a global interaction module maintains global coherence.
Figure~\ref{fig:method_overview} provides an overview of our framework.

\subsection{Semantic Decomposition and Representations}
Given a reference shape $\mathcal{S}$, we use PartSAM~\cite{zhu2026partsam} to obtain semantic parts
$\{\mathcal{S}_k\}_{k=1}^{N}$.
For each part, we extract a point cloud $\mathbf{P}_k$ and its global axis-aligned bounding box $\mathbf{B}_k$.
Using $\mathbf{B}_k$, we transform $\mathbf{P}_k$ into a canonicalized point cloud $\widetilde{\mathbf{P}}_k$ and represent the corresponding part mesh in the same local coordinate system.
Each part mesh is independently quantized to 1024 levels per axis, preserving the precision of small parts despite differences in global scale.

\subsection{Model Architecture}
We employ a shared hourglass transformer following
Meshtron~\cite{hao2024meshtron},
with three resolution stages: coordinate, vertex, and face.
The network aggregates every three coordinate tokens into a vertex
feature and every three vertex features into a face feature.
Symmetric upsampling restores coordinate-level resolution.

Semantic parts exhibit distinct local topology and geometry,
yet their generation must be coordinated to form a coherent object.
We therefore combine part-local modeling with global interaction.
Each stage of the hourglass transformer contains multiple blocks equipped with
part-aware self-attention (PASA) and part-aware cross-attention
(PACA) for part-local modeling.
We insert the Global Interaction Module (GIM) after PACA in
selected blocks within each stage, interleaving global interaction
with part-local processing.
GIM incorporates bounding-box and global point-cloud conditioning
to capture part layout and overall geometry.
It also enables direct communication across part sequences
through sparse attention to coordinate generation and promote
inter-part coherence.

\subsubsection{Part-Local Modeling}

We model the topology and target geometry of each semantic part through two complementary attention operations. Part-aware self-attention (PASA) captures dependencies among mesh
tokens within each part by applying self-attention independently
to each part sequence:
\begin{equation}
\operatorname{PASA}(\mathbf{x}^{(k)})
=
\operatorname{SelfAttn}(\mathbf{x}^{(k)}).
\end{equation}
This induces a block-diagonal attention pattern over the
concatenated sequence.

Part-aware cross-attention (PACA) then conditions each part
sequence on geometric and temporal features $\mathbf{C}_k$ obtained by concatenating
its canonicalized point-cloud features with a timestep embedding:
\begin{equation}
\begin{gathered}
\mathbf{C}_k
=
\operatorname{Concat}(
\mathcal{E}_{\mathrm{pc}}(\widetilde{\mathbf{P}}_k),
\mathcal{E}_{\mathrm{time}}(t)
), \\
\operatorname{PACA}(\mathbf{x}^{(k)},\mathbf{C}_k)
=
\operatorname{CrossAttn}(\mathbf{x}^{(k)},\mathbf{C}_k),
\end{gathered}
\end{equation}
where $\mathcal{E}_{\mathrm{pc}}$ denotes a pretrained
point-cloud encoder~\cite{zhao2023michelangelo}
and $\mathcal{E}_{\mathrm{time}}$ denotes the timestep embedder.

\begin{figure*}[t]
     \centering
     \includegraphics[width=\textwidth]{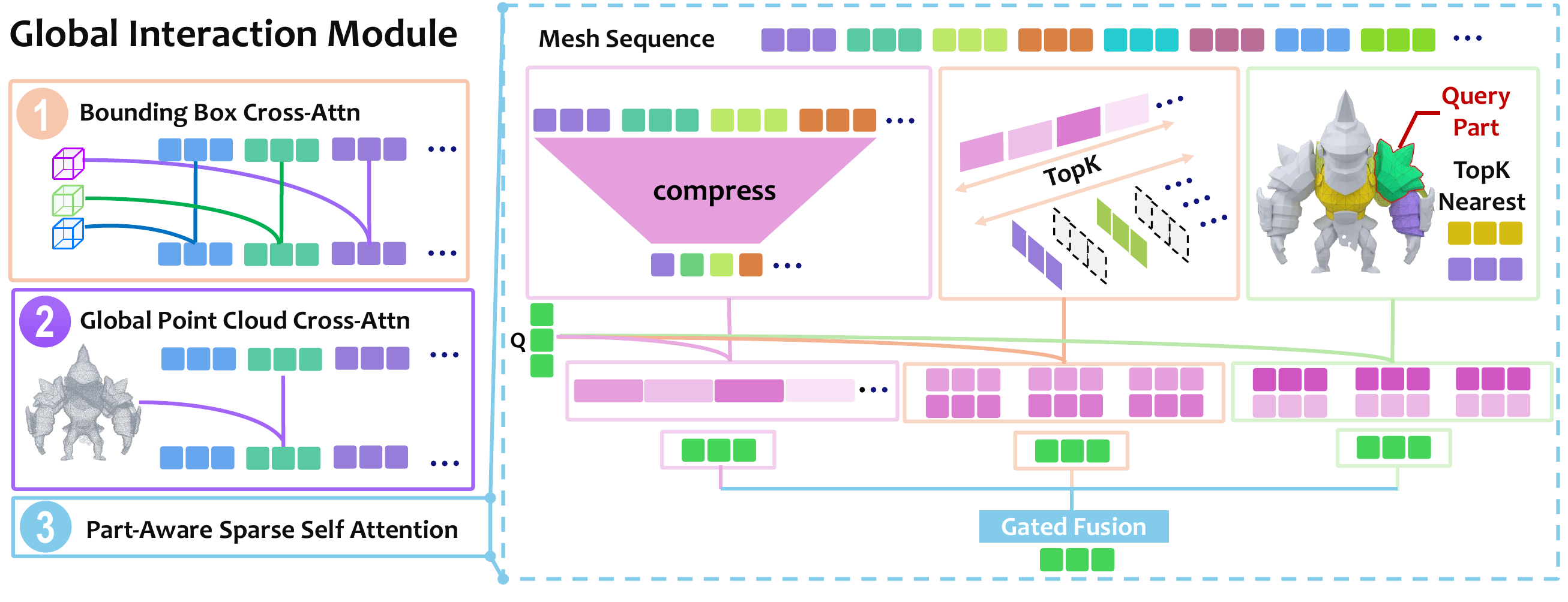}
     \caption{
\textbf{Global Interaction Module (GIM) and Part-Aware Sparse
Self-Attention (PASSA).}
Left: GIM combines bounding-box conditioning, global point-cloud
conditioning, and PASSA.
Right: PASSA integrates compressed global context with uncompressed
tokens from content-selected and spatially neighboring parts
through learned gated fusion.
}
\label{fig:method_passa}
\end{figure*}

\subsubsection{Global Interaction Module}
Part-local modeling captures the local topology and geometric
structure of each semantic part, but does not provide whole-shape
awareness or fine-grained interaction across parts.
To address these limitations, we introduce the Global Interaction
Module (GIM), which conditions each part sequence on its global
bounding box and the global reference point cloud, supplying
the global context absent from the canonicalized part inputs.
Beyond this geometric guidance, GIM coordinates part generation
through sparse attention, enabling fine-grained communication
between part sequences to maintain inter-part coherence
without dense attention over all mesh tokens.

\paragraph{Bounding-Box and Global-Geometry Conditioning.}
The part-local representation describes each part's geometry
but omits its position and relative scale within the object.
The first component of GIM supplies this spatial information
by conditioning each part sequence on its global bounding box.
We encode the eight ordered corners
$\{\mathbf{r}_{k,j}\}_{j=1}^{8}$ of $\mathbf{B}_k$
into bounding-box tokens $\mathbf{T}_k$:
\begin{equation}
\begin{gathered}
\mathbf{t}_{k,j}
=
\operatorname{MLP}_{\mathrm{bbox}}(\phi(\mathbf{r}_{k,j}))
+
\mathbf{e}_j, \\
\mathbf{T}_k
=
[\mathbf{t}_{k,1},\ldots,\mathbf{t}_{k,8}],
\end{gathered}
\end{equation}
where $\phi$ denotes Fourier encoding and $\mathbf{e}_j$ is a
learned corner-index embedding.
Each part sequence then attends exclusively to its own bounding-box tokens:
\begin{equation}
\mathbf{x}_{\mathrm{bbox}}^{(k)}
=
\operatorname{CrossAttn}_{\mathrm{bbox}}
(\mathbf{x}^{(k)},\mathbf{T}_k).
\end{equation}

Bounding boxes specify the spatial extent of individual parts
but do not describe the overall geometry of the object.
The second component of GIM provides this geometric context
through global point-cloud conditioning.
The joint sequence $\mathbf{x}_{\mathrm{bbox}}$ then attends
to features $\mathbf{C}^{\mathrm{global}}$ from the global
reference point cloud $\mathbf{P}^{\mathrm{global}}$:
\begin{equation}
\begin{gathered}
\mathbf{C}^{\mathrm{global}}
=
\mathcal{E}_{\mathrm{pc}}(\mathbf{P}^{\mathrm{global}}), \\
\mathbf{x}_{\mathrm{global}}
=
\operatorname{CrossAttn}_{\mathrm{global}}
(\mathbf{x}_{\mathrm{bbox}},\mathbf{C}^{\mathrm{global}}),
\end{gathered}
\end{equation}
where $\mathcal{E}_{\mathrm{pc}}$ is the same point-cloud encoder
used in PACA.

\begin{table*}
\centering

\caption{Quantitative comparison on artist meshes and dense meshes. Best results are in \textbf{bold} and the second-best are \underline{underlined}.}
\label{tab:quantitative_comparison}

\resizebox{\textwidth}{!}{%
\begin{tabular}{lcccccccccc}
\toprule
& \multicolumn{5}{c}{Artist Meshes}
& \multicolumn{5}{c}{Dense Meshes} \\
\cmidrule(lr){2-6}
\cmidrule(lr){7-11}
Method
& $\mathrm{CD}_{\ell_1}\downarrow$
& $\mathrm{CD}_{\ell_2}(\times 10^3)\downarrow$
& $\mathrm{HD}\downarrow$
& $\lvert\mathrm{NC}\rvert\uparrow$
& $\mathrm{EF1}\uparrow$
& $\mathrm{CD}_{\ell_1}\downarrow$
& $\mathrm{CD}_{\ell_2}(\times 10^3)\downarrow$
& $\mathrm{HD}\downarrow$
& $\lvert\mathrm{NC}\rvert\uparrow$
& $\mathrm{EF1}\uparrow$ \\
\midrule
DeepMesh~\cite{zhao2025deepmesh}
& 0.0107 & 0.132 & 0.0562 & 0.878 & 0.373
& 0.0143 & 0.221 & 0.0716 & 0.839 & 0.109 \\
FastMesh~\cite{kim2026fastmesh}
& 0.0204 & 0.402 & 0.0590 & 0.796 & 0.131
& 0.0207 & 0.424 & 0.0781 & 0.760 & 0.033 \\
MeshMosaic~\cite{xu2026meshmosaic}
& 0.0106 & 0.141 & 0.0624 & 0.884 & 0.429
& 0.0125 & 0.170 & 0.0708 & 0.855 & \underline{0.163} \\
MeshRipple~\cite{Lin_2026_CVPR}
& 0.0127 & 0.203 & 0.0673 & 0.852 & 0.239
& 0.0209 & 0.494 & 0.1054 & 0.752 & 0.034 \\
MeshSilksong~\cite{songtopology}
& 0.0121 & 0.162 & 0.0602 & 0.859 & 0.236
& 0.0171 & 0.355 & 0.0873 & 0.838 & 0.078 \\
MeshFlow~\cite{li2026meshflow}
& 0.0161 & 0.197 & \underline{0.0442} & 0.797 & 0.082
& 0.0195 & 0.266 & 0.0544 & 0.754 & 0.012 \\
TSSR~\cite{song2025tssr}
& \underline{0.0090} & \underline{0.099}
& 0.0513 & \underline{0.917} & \underline{0.536}
& \underline{0.0123} & 0.128
& 0.0604 & \underline{0.895} & 0.111 \\
LATO.2~\cite{long2026lato2factorized3dmesh}
& 0.0113 & 0.111 & 0.0448 & 0.835 & 0.200
& 0.0126 & \underline{0.113} & \underline{0.0472}
& 0.824 & 0.068 \\
\midrule
\textbf{Ours}
& \textbf{0.0077} & \textbf{0.048} & \textbf{0.0281}
& \textbf{0.934} & \textbf{0.683}
& \textbf{0.0100} & \textbf{0.079} & \textbf{0.0446}
& \textbf{0.920} & \textbf{0.267} \\
\bottomrule
\end{tabular}%
}
\end{table*}

\paragraph{Flexible Inter-Part Sparse Attention.}
Geometric conditioning aligns parts with the reference shape,
but direct interaction across parts is also needed
to maintain inter-part coherence during denoising.
Since dense inter-part attention incurs quadratic cost in total
sequence length, we introduce part-aware sparse self-attention
(PASSA) as GIM's third component.
PASSA combines three complementary routes: compressed global
interaction, content-adaptive interaction, and spatial neighbor
interaction (Fig.~\ref{fig:method_passa}).
All routes exclude the query part, leaving intra-part dependencies
to PASA.

\emph{Compressed global interaction.}
To provide each part with access to the overall generation state
at low cost, we pool each part $j$ along its sequence
dimension to obtain compressed tokens $\overline{\mathbf{x}}^{(j)}$.
For query part $i$, we concatenate the compressed tokens of other
parts into a context $\mathbf{C}_i^{\mathrm{cmp}}$:
\begin{equation}
\mathbf{O}_i^{\mathrm{cmp}}
=
\operatorname{CrossAttn}_{\mathrm{cmp}}
(\mathbf{x}^{(i)},\mathbf{C}_i^{\mathrm{cmp}}).
\end{equation}
This route provides object-wide context, while the following
two routes enable fine-grained communication through
uncompressed tokens.

\emph{Content-adaptive interaction.}
To capture fine-grained relationships between relevant parts,
the content-adaptive route selects a small set of source parts
for interaction through uncompressed tokens.
We measure content affinity $s_{ij}$ between the query sequence
$\mathbf{x}^{(i)}$ and each source's compressed tokens
$\overline{\mathbf{x}}^{(j)}$, and retain the top-$k_r$ parts:
\begin{equation}
\mathcal{S}_i
=
\operatorname{TopK}_{j\neq i}(s_{ij},k_r).
\end{equation}
The context $\mathbf{C}_i^{\mathrm{content}}$ concatenates the
uncompressed tokens of the selected parts in $\mathcal{S}_i$.
The query part then attends to this context:
\begin{equation}
\mathbf{O}_i^{\mathrm{content}}
=
\operatorname{CrossAttn}_{\mathrm{content}}
(\mathbf{x}^{(i)},\mathbf{C}_i^{\mathrm{content}}).
\end{equation}
This route enables detailed interaction with relevant parts
even when they are spatially distant.

\emph{Spatial neighbor interaction.}
Content affinity alone may overlook spatially adjacent parts
whose attachment regions require coordination.
We therefore select $k_n$ neighboring parts based on
bounding-box proximity:
\begin{equation}
\mathcal{N}_i
=
\operatorname{NeighborTopK}
(\mathbf{B}_i,\{\mathbf{B}_j\}_{j\neq i},k_n).
\end{equation}
We concatenate the uncompressed tokens of the neighbors in
$\mathcal{N}_i$ into a context $\mathbf{C}_i^{\mathrm{nbr}}$
for cross-attention:
\begin{equation}
\mathbf{O}_i^{\mathrm{nbr}}
=
\operatorname{CrossAttn}_{\mathrm{nbr}}
(\mathbf{x}^{(i)},\mathbf{C}_i^{\mathrm{nbr}}).
\end{equation}
This route enables neighboring parts to exchange detailed geometric
information around their attachment regions, promoting connectivity
and inter-part coherence.

Finally, we fuse the three route outputs using learnable per-head gates:
\begin{equation}
\begin{gathered}
\boldsymbol{\alpha}_h
=
\operatorname{softmax}(\mathbf{a}_h), \\
\mathbf{O}_{i,h}
=
\alpha_h^{\mathrm{cmp}}\mathbf{O}_{i,h}^{\mathrm{cmp}}
+
\alpha_h^{\mathrm{content}}\mathbf{O}_{i,h}^{\mathrm{content}}
+
\alpha_h^{\mathrm{nbr}}\mathbf{O}_{i,h}^{\mathrm{nbr}}
\end{gathered}
\end{equation}
where $\mathbf{a}_h \in \mathbb{R}^{3}$ contains the
gate logits for head $h$.

\subsection{Training and Inference}
\paragraph{Training Strategy.}
We adopt a two-stage curriculum learning strategy.
To learn rich geometric and topological priors, we first pretrain
the model on high-quality single-object meshes without semantic
decomposition.
We then adapt the model to multi-part generation, introducing
bounding-box and global point-cloud conditioning before enabling
sparse inter-part attention.

\paragraph{Optimization Objective.}
We jointly optimize denoising, token-confidence, and intra-part
connection objectives~\cite{song2025tssr}.
These objectives supervise token prediction and token-confidence
estimation for inference-time remasking, and encourage consistent
predictions for vertices shared by multiple faces within each part.
To encourage inter-part coherence, we introduce an inter-part
connection loss $\mathcal{L}_{\mathrm{inter}}$ for vertices shared
across parts.
The loss measures the Wasserstein distance between the predicted
coordinate distributions after they are mapped to a common
global frame.

The overall objective is:
\begin{equation}
\mathcal{L}
=
\mathcal{L}_{\mathrm{denoise}}
+
\mathcal{L}_{\mathrm{conf}}
+
\mathcal{L}_{\mathrm{intra}}
+
\lambda_{\mathrm{inter}}\mathcal{L}_{\mathrm{inter}},
\end{equation}
where $\lambda_{\mathrm{inter}}$ weights the inter-part
consistency loss. Details of these objectives are provided in
Appendix C.

\paragraph{Inference Process.}
At inference, given a target face budget $F_k$ for part $k$, we initialize
$\mathbf{x}^{(k)}_T$ with $L_k=9F_k$ mask tokens and concatenate
the sequences into $\mathbf{x}_T$, retaining part assignments.
Following TSSR's hybrid sampling strategy~\cite{song2025tssr},
we iteratively complete masked tokens, refine coordinate
predictions, and remask tokens with low predicted confidence.
All parts are denoised simultaneously throughout sampling,
with GIM coordinating generation through global conditioning
and inter-part communication.
After denoising, we map part coordinates back to the global
frame using their bounding boxes to obtain the complete mesh.

\begin{figure*}[t!]

    \centering
    \includegraphics[width=\textwidth]{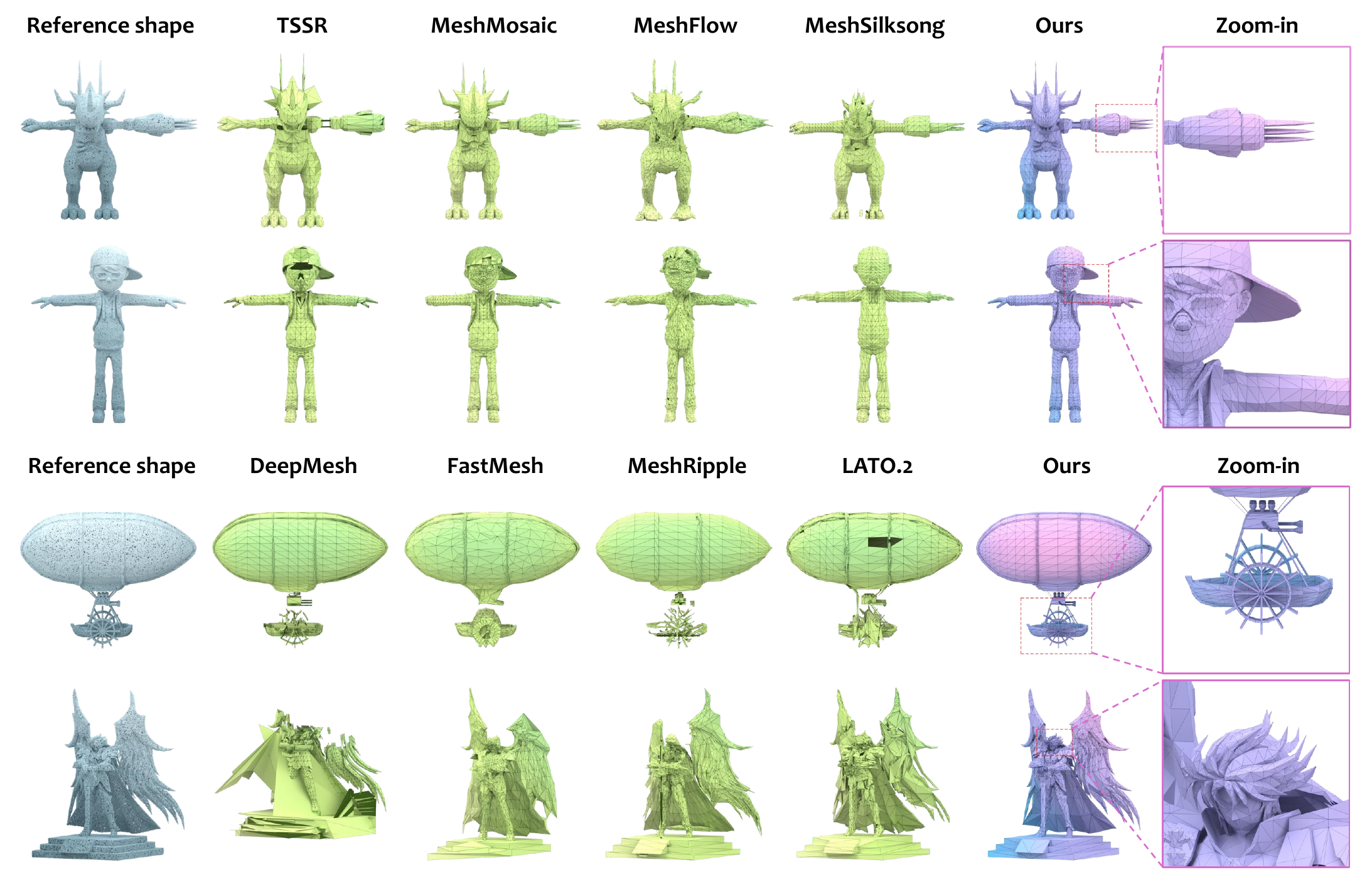}
    \caption{
    \textbf{Qualitative comparisons with baseline methods.}
    DisCoMesh better preserves intricate geometric structures
    while maintaining coherent connections between parts.
    }
    \vspace{-1em}
    \label{fig:qualitative_comparison}
\end{figure*}

\section{Experiments}
\subsection{Experimental Setup}

\paragraph{Datasets.}
We first pretrain on filtered single-object meshes without
semantic decomposition, using G-Objaverse~\cite{zuo2024sparse3d,qiu2024richdreamer,objaverse}, HSSD~\cite{khanna2024habitat},
3D-FUTURE~\cite{fu20213d}, and Objaverse-XL~\cite{objaverseXL}.
Multi-part training then uses PartVerseXL~\cite{ding2026fullpart},
PartNeXt~\cite{wang2026partnext}, and G-Objaverse meshes
segmented by PartSAM~\cite{zhu2026partsam}. Dataset and implementation details are provided in
Appendices~A and~C.

\paragraph{Baselines and Evaluation Protocol.}

We compare DisCoMesh with eight shape-conditioned baselines
on shared artist-mesh and dense-mesh test sets:
DeepMesh~\cite{zhao2025deepmesh},
FastMesh~\cite{kim2026fastmesh},
MeshMosaic~\cite{xu2026meshmosaic},
MeshRipple~\cite{Lin_2026_CVPR},
MeshFlow~\cite{li2026meshflow}, MeshSilksong~\cite{songtopology}, TSSR~\cite{song2025tssr} and LATO.2~\cite{long2026lato2factorized3dmesh}.
We report $\mathrm{CD}_{\ell_1}$, $\mathrm{CD}_{\ell_2}$, HD,
$\lvert\mathrm{NC}\rvert$, and EF1. Appendix~D provides details of the test sets, metric definitions, and evaluation protocols.

\subsection{Comparisons}

\paragraph{Quantitative Comparisons.}
Table~\ref{tab:quantitative_comparison} presents quantitative comparisons
on the artist-mesh and dense-mesh test sets.
The results demonstrate that DisCoMesh achieves better surface
and sharp-edge recovery than competing methods on both test sets.

\begin{figure}
    \centering
    \includegraphics[width=\linewidth]{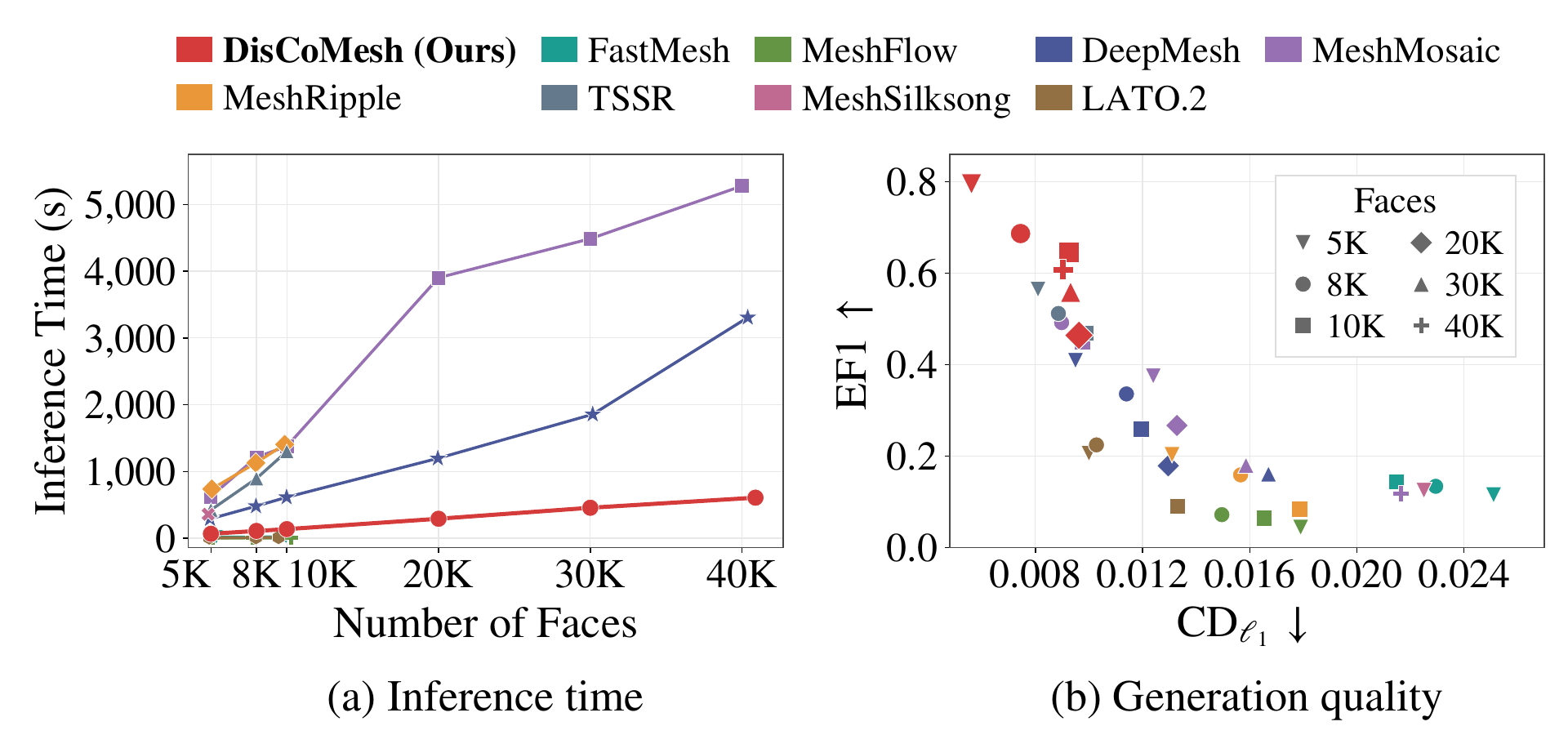}
    \caption{
    \textbf{Inference efficiency across face-count ranges.}
    (a) Inference time versus output face count.
    (b) Surface and sharp-edge recovery measured by
    $\mathrm{CD}_{\ell_1}$ and EF1.
    Colors denote methods, while marker shapes in (b)
    distinguish face-count ranges.
    }
    \vspace{-1em}
    \label{fig:efficiency}
\end{figure}

\paragraph{Inference Efficiency.}
Fig.~\ref{fig:efficiency} compares inference time and generation
quality across different face-count ranges.
All timing measurements are conducted on a single NVIDIA A800 GPU.
The results show that DisCoMesh combines high geometric fidelity
with efficient inference: it is substantially faster than methods
with comparable generation quality, while achieving better quality
and scalability than faster alternatives, highlighting a favorable
balance between inference speed, generation quality, and output
complexity.

\vspace{-1em}
\paragraph{Qualitative Comparisons.}

Fig.~\ref{fig:qualitative_comparison} presents qualitative
comparisons with the baselines.
DisCoMesh better preserves intricate geometric structures
while maintaining coherent connections between parts.
The zoomed-in views further highlight fine local details
and clean mesh topology.

\begin{figure*}[htbp]
    \centering
    \includegraphics[width=\textwidth]{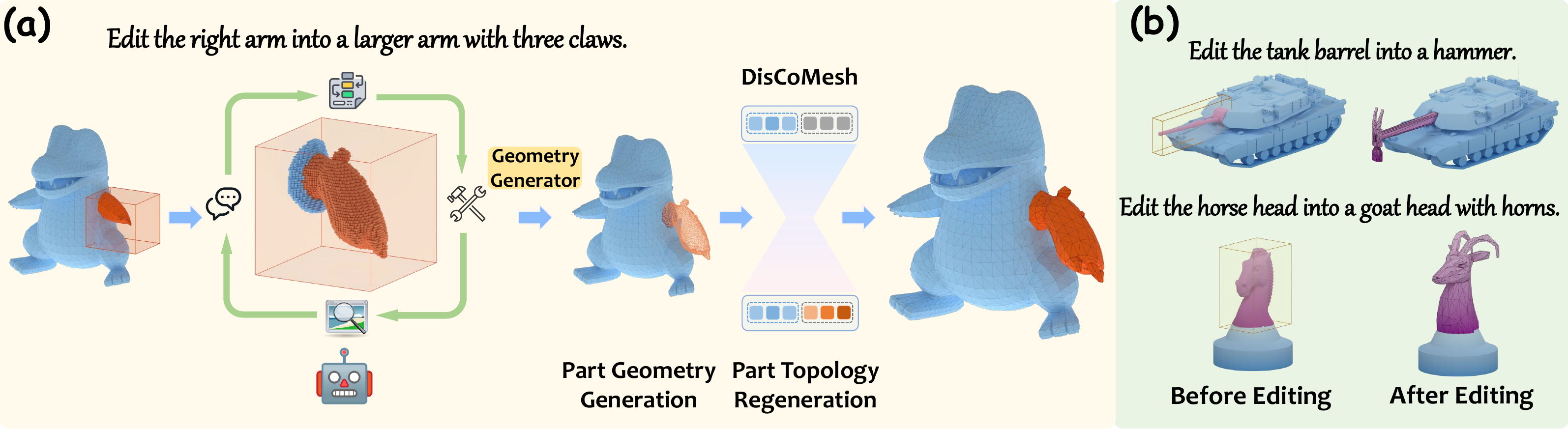}
    \caption{
    \textbf{Agentic mesh editing pipeline and results.}
    (a) The agent iteratively plans and executes voxel edits,
    using rendered previews and user feedback.
    A 3D geometry generator converts the edited voxels into
    reference geometry, which guides DisCoMesh in regenerating
    the selected part while preserving the geometry and topology
    of all unedited parts.
    (b) Text-guided edits transform a tank barrel into a hammer
    and a horse head into a goat head with horns.
    }
    \label{fig:flexible_agentic_editing_method}
    \label{fig:flexible_agentic_editing_results}
\end{figure*}

\subsection{Ablation Study}

We conduct all ablations on a dedicated test set of 200 shapes
held out from training.
\paragraph{Global Geometry Conditioning.}
We ablate bounding-box and global point-cloud conditioning
individually and jointly to assess how global context supports
part-wise generation, with part-aware sparse attention disabled
in all variants.
Table~\ref{tab:global_condition_ablation} shows that combining
both conditions improves geometric fidelity over either alone,
highlighting their complementary spatial and geometric guidance.

\begin{table}
\centering
\renewcommand{\arraystretch}{1.05}
\caption{
Ablation of bounding-box condition and global point cloud
condition in Global Interaction Module.
The best results are shown in \textbf{bold}.
}
\label{tab:global_condition_ablation}
\footnotesize
\setlength{\tabcolsep}{3pt}
\resizebox{\columnwidth}{!}{%
\begin{tabular}{@{}lccccc@{}}
\toprule
Variant
& $\mathrm{CD}_{\ell_1}\downarrow$
& $\mathrm{CD}_{\ell_2}(\times 10^3)\downarrow$
& $\mathrm{HD}\downarrow$
& $\lvert\mathrm{NC}\rvert\uparrow$
& $\mathrm{EF1}\uparrow$ \\
\midrule
w/o BBox Cond.
& 0.0079 & 0.054 & 0.0374 & 0.910 & 0.679 \\
w/o Global PC Cond.
& 0.0079 & 0.054 & 0.0373 & 0.909 & 0.676 \\
w/o Both Cond.
& 0.0083 & 0.072 & 0.0459 & 0.905 & 0.653 \\
\midrule
Both Cond.
& \textbf{0.0078}
& \textbf{0.050}
& \textbf{0.0359}
& \textbf{0.911}
& \textbf{0.682} \\
\bottomrule
\end{tabular}%
}
\end{table}

\paragraph{Sparse Attention Routes and Fusion.}
We evaluate variants that remove each route individually or
replace learned fusion with equal-weight averaging.
Table~\ref{tab:sparse_routes_ablation} shows that all three
interaction routes and learned fusion contribute to mesh
generation quality.
\begin{table}
\centering
\caption{
Ablation of sparse attention routes and learned fusion.
The best results are shown in \textbf{bold}.
}
\label{tab:sparse_routes_ablation}
\footnotesize
\setlength{\tabcolsep}{3pt}
\resizebox{\linewidth}{!}{%
\begin{tabular}{@{}lccccc@{}}
\toprule
Variant
& $\mathrm{CD}_{\ell_1}\downarrow$
& $\mathrm{CD}_{\ell_2}(\times 10^3)\downarrow$
& $\mathrm{HD}\downarrow$
& $\lvert\mathrm{NC}\rvert\uparrow$
& $\mathrm{EF1}\uparrow$ \\
\midrule
w/o Compressed Global
& 0.0077 & 0.040 & 0.0266 & \textbf{0.913} & 0.690 \\
w/o Content-Adaptive
& 0.0076 & 0.039 & 0.0270 & 0.912 & 0.688 \\
w/o Spatial Neighbor
& 0.0076 & 0.038 & 0.0260 & 0.911 & 0.687 \\
Equal-Weight Fusion
& 0.0076 & 0.038 & 0.0262 & 0.911 & 0.684 \\
\midrule
Full Model
& \textbf{0.0075}
& \textbf{0.037}
& \textbf{0.0239}
& \textbf{0.913}
& \textbf{0.693} \\
\bottomrule
\end{tabular}%
}
\end{table}

\paragraph{Inter-Part Coherence.}
We ablate sparse inter-part attention and the inter-part loss
individually and jointly to assess their contributions to
seam alignment, measured by the mean seam vertex distance (MSVD):
\begin{equation}
\begin{aligned}
\operatorname{MSVD}_{ij}
&=
\frac{
\sum_{\mathbf{v}\in\mathcal{V}_{ij}}
\min_{\mathbf{u}\in\mathcal{V}_{ji}}
\|\mathbf{v}-\mathbf{u}\|_2
}{
|\mathcal{V}_{ij}|+|\mathcal{V}_{ji}|
} \\
&\quad+
\frac{
\sum_{\mathbf{u}\in\mathcal{V}_{ji}}
\min_{\mathbf{v}\in\mathcal{V}_{ij}}
\|\mathbf{u}-\mathbf{v}\|_2
}{
|\mathcal{V}_{ij}|+|\mathcal{V}_{ji}|
},
\end{aligned}
\end{equation}
where $\mathcal{V}_{ij}$ and $\mathcal{V}_{ji}$ are the
vertex sets on either side of the shared seam between
generated parts $i$ and $j$. Table~\ref{tab:interpart_ablation} shows that combining
both components reduces MSVD from 0.0048 to 0.0021,
highlighting the complementary roles of inter-part
communication and consistency supervision in aligning
adjacent parts.

\begin{table}
\centering
\caption{
Ablation of sparse attention and Inter-Part loss.
The best results are in \textbf{bold}.
}
\label{tab:interpart_ablation}
\small
\begin{tabular}{@{}lcccc@{}}
\toprule
Variant
& \shortstack{w/o Sparse\\Attention}
& \shortstack{w/o Inter-Part\\Loss}
& \shortstack{w/o\\Both}
& \shortstack{Full\\Model} \\
\midrule
$\mathrm{MSVD}\downarrow$
& 0.0038 & 0.0037 & 0.0048 & \textbf{0.0021} \\
\bottomrule
\end{tabular}
\vspace{-1em}
\end{table}

\subsection{Flexible Agentic Editing}
DisCoMesh's part-wise formulation enables localized regeneration
while preserving the rest of the mesh.
We use voxel layouts as a directly editable 3D representation
for agentic control, without an additional mesh-editing model.
Fig.~\ref{fig:flexible_agentic_editing_method}(a) illustrates
the editing workflow.

Given a target part, a user-specified bounding box, and a text or image prompt, the agent examines the target and neighboring
parts, including voxelized attachment regions, and creates a coarse
voxel layout within the box.
It plans and iteratively adds, removes, or reshapes voxels,
using rendered previews and user feedback to refine the component's
shape and fit with neighboring parts.

The agent then converts the finalized layout into detailed reference
geometry using an off-the-shelf 3D generation tool~\cite{xiang2025structured}.
Conditioned on this reference, DisCoMesh performs multi-part
\textbf{repainting}, regenerating only the selected component
while preserving the geometry and topology of all unselected parts.
Figure~\ref{fig:flexible_agentic_editing_results}(b) shows diverse
part-level edits that maintain coherent attachments to the
original shapes. Additional examples of downstream applications are provided
in Appendix~B.

\section{Conclusion}

We presented DisCoMesh, which formulates artist mesh generation
as simultaneous discrete diffusion over semantic parts, removing
the need for a predefined generation order and coordinating
part generation through sparse cross-part interactions.
By coupling detailed local modeling with global coordination,
DisCoMesh produces intricately detailed artist meshes with coherent
inter-part connections, achieving superior geometric fidelity
and a favorable balance between generation quality and inference
efficiency.
The resulting part-level control enables flexible agentic editing
while preserving unedited geometry and topology, and supports
a broad range of downstream applications.

\section*{LLM Usage Statement}
During manuscript preparation, we used ChatGPT to assist with
language polishing and editing. We use GPT-5.6 Sol as the underlying model for our editing agent, which creates and modifies voxel layouts to support localized mesh editing. This methodological use is described in the
corresponding sections of the paper.

External AI writing assistants were not used to develop the
research ideas, construct datasets, or conduct experiments.
The authors were responsible for organizing and reporting
the experimental results.
All AI-assisted text was revised and approved by the authors.
We take full responsibility for the final content of this work,
including text produced with the assistance of generative AI.

{
    \small
    \bibliographystyle{ieeenat_fullname}
    \bibliography{main}
}

\clearpage
\vspace{5em}
\vspace{5em}

\maketitlesupplementary
\vspace{5em}

\appendix

This supplement describes dataset construction and preprocessing
(Section~\ref{sec:appendix_dataset_construction}).
It then compares DisCoMesh with a semi-autoregressive
diffusion variant using the same backbone.
DisCoMesh achieves better generation quality and faster
inference.
Additional results cover sparse attention efficiency,
face-budget robustness, and more generation and editing
examples (Section~\ref{sec:additional_results}).
Training details and objectives are provided in
Section~\ref{sec:appendix_training_details}, with evaluation
protocols and metrics in
Section~\ref{sec:appendix_evaluation_details}.
We discuss mesh representation and sparse attention design
(Section~\ref{app:discussion}) and describe the agentic editing
workflow (Section~\ref{sec:appendix_agentic_editing}).

\section{Dataset Construction and Preprocessing}
\label{sec:appendix_dataset_construction}

\subsection{Single-Entity Dataset}
\label{sec:appendix_single_entity_dataset}

\paragraph{Data Sources.}
We assemble the single-entity dataset from publicly available 3D
collections, including G-Objaverse~\cite{zuo2024sparse3d,qiu2024richdreamer}, 3D-FUTURE~\cite{fu20213d}, HSSD~\cite{khanna2024habitat}, and Objaverse-XL~\cite{objaverseXL}.
To obtain a consistent mesh representation for filtering,
we apply scene-node transformations, merge scene geometries,
and triangulate polygonal faces.

\paragraph{Geometric Filtering.}
After mesh standardization, we filter the meshes by face count
and geometric quality.
We retain meshes containing between 200 and 7,000 triangular
faces after cleaning, excluding overly coarse assets while
keeping training sequences within the length supported by
the single-entity model.

We assess face-area imbalance using the Gini coefficient.
For a mesh with $F$ triangular faces and face areas
$\{a_i\}_{i=1}^{F}$, we define
\begin{equation}
    G_{\mathrm{area}}
    =
    \frac{
        \sum_{i=1}^{F}\sum_{j=1}^{F}\lvert a_i-a_j\rvert
    }{
        2F\sum_{i=1}^{F}a_i
    }.
    \label{eq:face_area_gini}
\end{equation}
A high $G_{\mathrm{area}}$ indicates that a small fraction of faces
accounts for a large proportion of the surface area, helping identify
meshes with dominant planar artifacts.
We additionally record the minimum and maximum face areas,
the area proportion occupied by the largest faces, and the fraction
of near-zero-area faces to identify concentrated surface coverage
and degenerate geometry.

We also use the vertex-to-face ratio to assess vertex sharing:
a high ratio can indicate triangle soups or fragmented meshes
with limited connectivity between faces.

Finally, we assess open or fragmented surfaces using the number
of boundary loops, the total boundary-edge count, and the size
of the largest boundary loop.
We also detect large extraneous ground or background planes
based on their spatial extent and proportion of the total
surface area.

After geometric filtering, the single-entity dataset contains
approximately 92K meshes, with the face-count distribution shown
in the left panel of Fig.~\ref{fig:dataset_distributions}.

\begin{figure}[htbp]
    \centering
    \begin{minipage}[t]{0.48\linewidth}
        \centering
        \includegraphics[width=\linewidth]{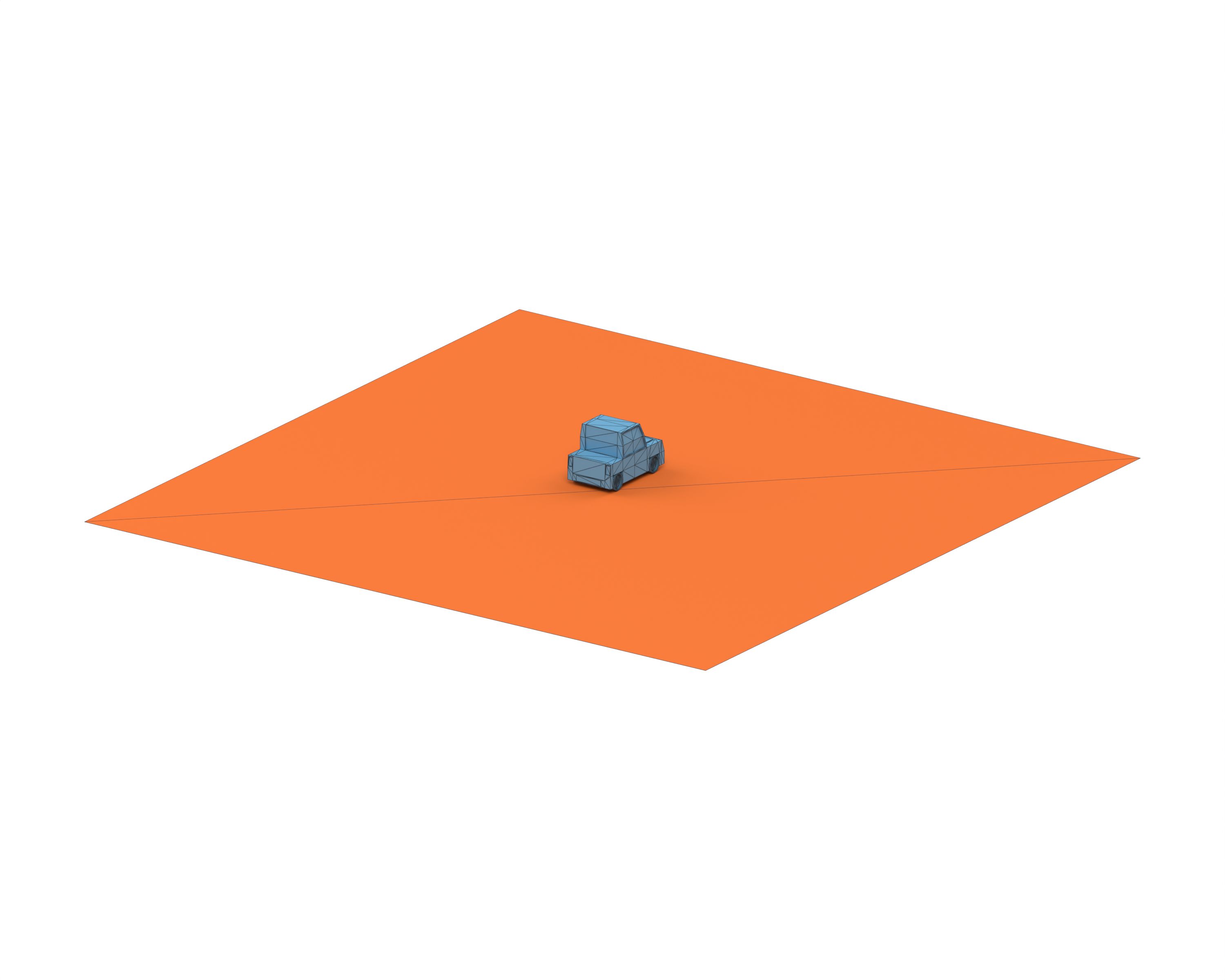}\\[0.4em]
        \small $G_{\mathrm{area}}=0.990$
    \end{minipage}
    \hfill
    \begin{minipage}[t]{0.48\linewidth}
        \centering
        \includegraphics[width=\linewidth]{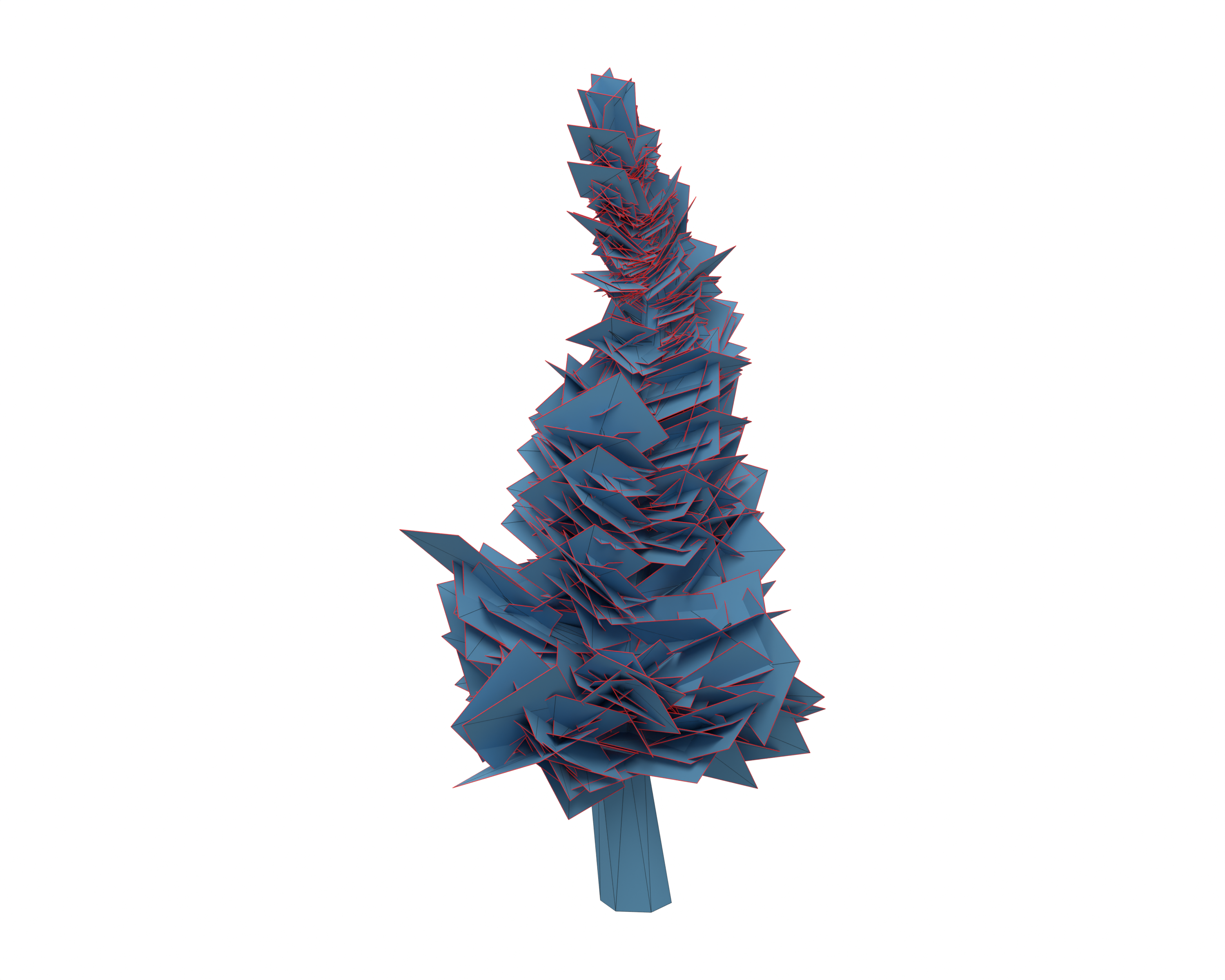}\\[0.4em]
        \small Number of boundary loops: 506
    \end{minipage}
    \caption{
    \textbf{Examples rejected during geometric filtering.}
    Left: a large ground plane dominates the surface area,
    highlighted in orange.
    Right: numerous open leaf surfaces produce many boundary loops,
    with boundary edges marked in red.
    }
    \label{fig:single_entity_filter_failures}
\end{figure}

Representative rejected assets include meshes dominated by large
ground planes and those containing numerous open, sheet-like
components, identified through face-area imbalance and boundary
statistics, respectively
(Fig.~\ref{fig:single_entity_filter_failures}).

\subsection{Multi-Part Dataset}
\label{sec:appendix_multi_part_dataset}

\paragraph{Data Sources.}
We construct the multi-part dataset from
PartVerseXL~\cite{ding2026fullpart} and
PartNeXt~\cite{wang2026partnext}, both of which provide
part-level decompositions of complete 3D shapes.
To increase shape diversity, we additionally apply
PartSAM~\cite{zhu2026partsam} to geometrically filtered meshes
from G-Objaverse.

\begin{figure*}[t]
    \centering
    \includegraphics[width=\textwidth]{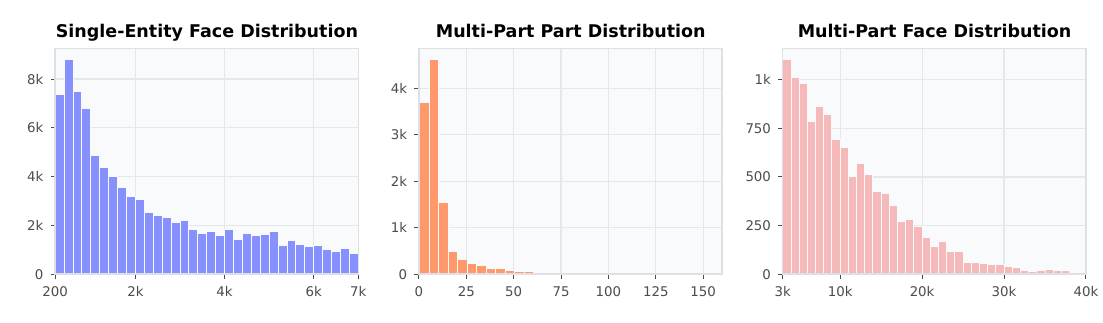}
    \caption{
    \textbf{Dataset statistics.}
    Left: face-count distribution of single-entity meshes.
    Middle: part-count distribution of multi-part shapes.
    Right: total face-count distribution of multi-part shapes.
    }
    \label{fig:dataset_distributions}
\end{figure*}

\paragraph{Filtering.}
For PartVerseXL and PartNeXt, we retain shapes with total face
counts between 3,000 and 40,000.
Each shape contains between 3 and 100 parts, each with more
than 100 and at most 7,000 triangular faces.
We further filter out incorrect segmentations and low-quality data
using Gini coefficients of face areas within parts and of surface
area, face count, and bounding-box volume across parts.
PartSAM decompositions follow the same total face-count range
and per-part upper limit.

After filtering and deduplication, the multi-part dataset contains
approximately 11K shapes, with part-count and total face-count
distributions shown in the middle and right panels of
Fig.~\ref{fig:dataset_distributions}, respectively.

\begin{figure}[htbp]
    \centering
    \includegraphics[width=\linewidth]{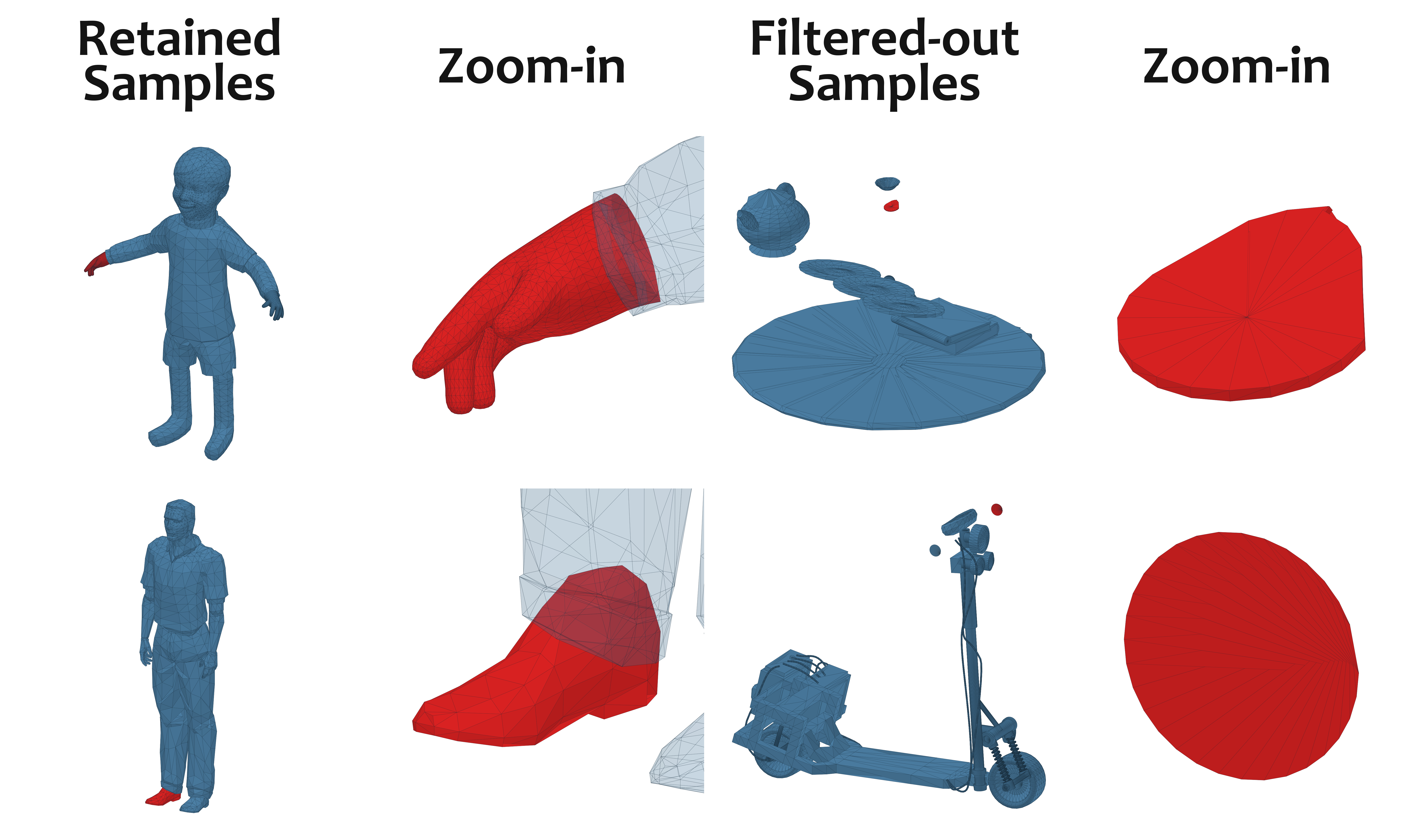}
    \caption{\textbf{Examples of retained and filtered-out data.}
    In each row, the first two columns show a retained sample and its
    close-up, while the last two show a filtered-out sample and its close-up.
    Red highlights the small parts under examination.
    Small, meaningful parts are retained, while incorrect segmentations
    and low-quality data are filtered out.}
    \label{fig:data_filtering_examples}
\end{figure}

\paragraph{Examples of data filtering.}
Figure~\ref{fig:data_filtering_examples} presents retained and filtered-out
samples, both containing small parts. The retained examples include
meaningful parts with intricate geometry, such as hands and shoes,
while the filtered-out examples contain incorrect segmentations or
low-quality data. These examples illustrate that our filtering preserves
small, intricate, and meaningful parts while removing problematic data.

\section{Additional Results and Comparisons}
\label{sec:additional_results}

\subsection{Additional Qualitative Comparisons}
\label{sec:appendix_qualitative}

\begin{figure*}[htbp]
    \centering
    \includegraphics[width=\textwidth]{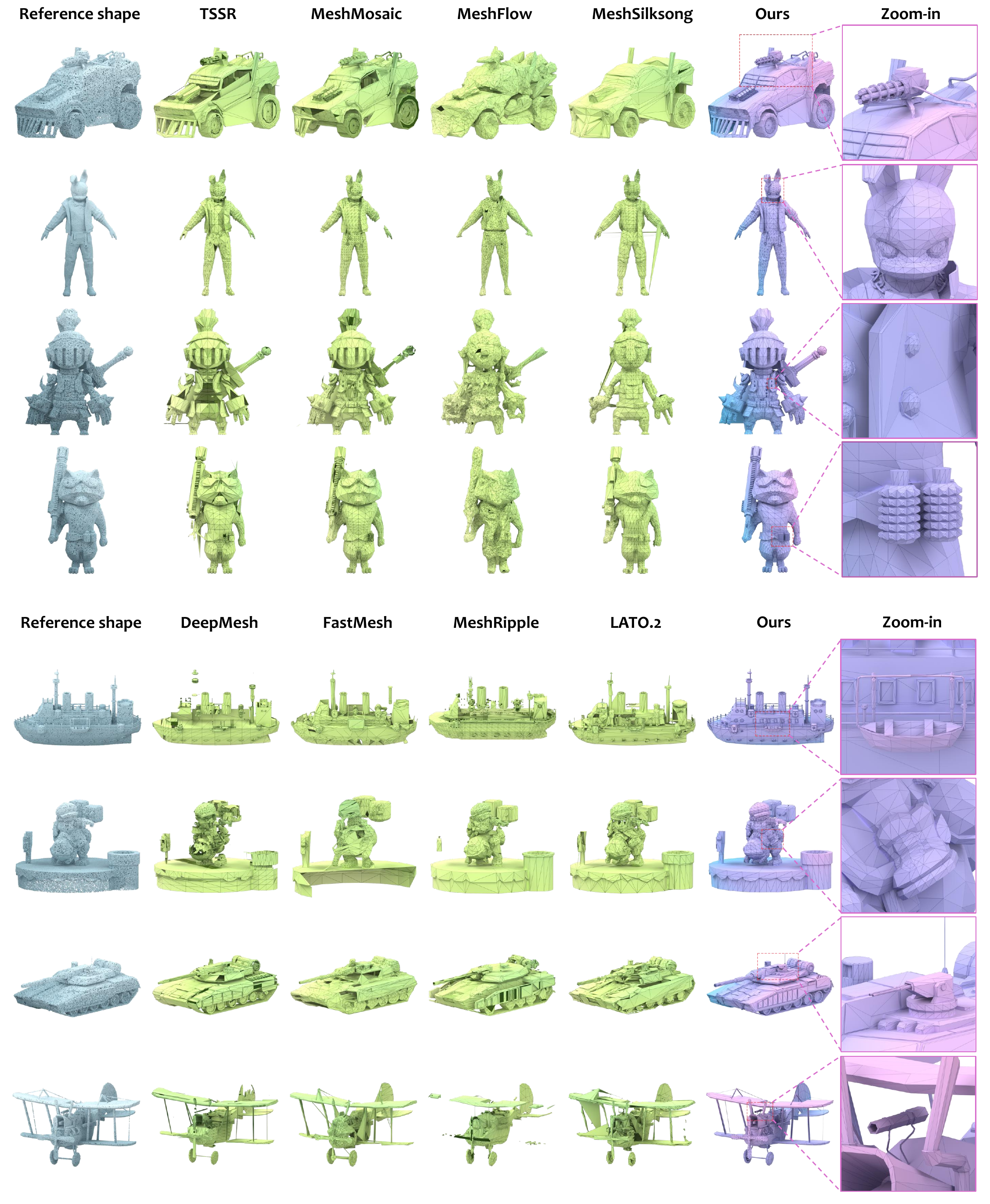}
    \caption{
    \textbf{Additional qualitative comparisons with baseline methods.}
    DisCoMesh preserves detailed geometry and coherent part
    structures across diverse shapes.
    Zoomed-in views highlight fine local details and clean
    mesh topology.
    }
    \label{fig:appendix_qualitative}
\end{figure*}

DisCoMesh preserves detailed part geometry across a variety of
characters and mechanical objects, including small attachments
and intricate surface structures.
Additional comparisons in Fig.~\ref{fig:appendix_qualitative}
illustrate these advantages over the baselines, with zoomed-in
views highlighting fine local details and clean mesh topology.

\subsection{Comparison with Sequential Part Generation}
\label{sec:sequential_comparison}

Because the official code and pretrained weights of PartDiffuser~\cite{yang2026partdiffuser} are not publicly available, we construct a controlled baseline by training a semi-autoregressive diffusion variant using the exact same training data, backbone, and discrete mesh representation as DisCoMesh. Following PartDiffuser, this variant orders parts via breadth-first search (BFS) traversal over the part adjacency graph and generates them autoregressively with KV caching, while denoising tokens within each part in parallel. Both methods use the same sampling settings. Table~\ref{tab:sequential_comparison} shows that DisCoMesh achieves substantially better generation quality across all metrics.

\begin{table}[htbp]
\centering
\caption{
Generation quality of DisCoMesh and its semi-autoregressive variant.
The best results are in \textbf{bold}.
}
\label{tab:sequential_comparison}

\resizebox{\linewidth}{!}{%
\begin{tabular}{@{}lccccc@{}}
\toprule
Method
& $\mathrm{CD}_{\ell_1}\downarrow$
& $\mathrm{CD}_{\ell_2}(\times 10^3)\downarrow$
& $\mathrm{HD}\downarrow$
& $\lvert\mathrm{NC}\rvert\uparrow$
& $\mathrm{EF1}\uparrow$ \\
\midrule
DisCoMesh
& \textbf{0.0075}
& \textbf{0.037}
& \textbf{0.0239}
& \textbf{0.913}
& \textbf{0.693} \\
Semi-autoregressive
& 0.0099 & 0.097 & 0.0698 & 0.874 & 0.518 \\
\bottomrule
\end{tabular}%
}
\end{table}

\begin{figure}[htbp]
    \centering
    \includegraphics[width=\linewidth]{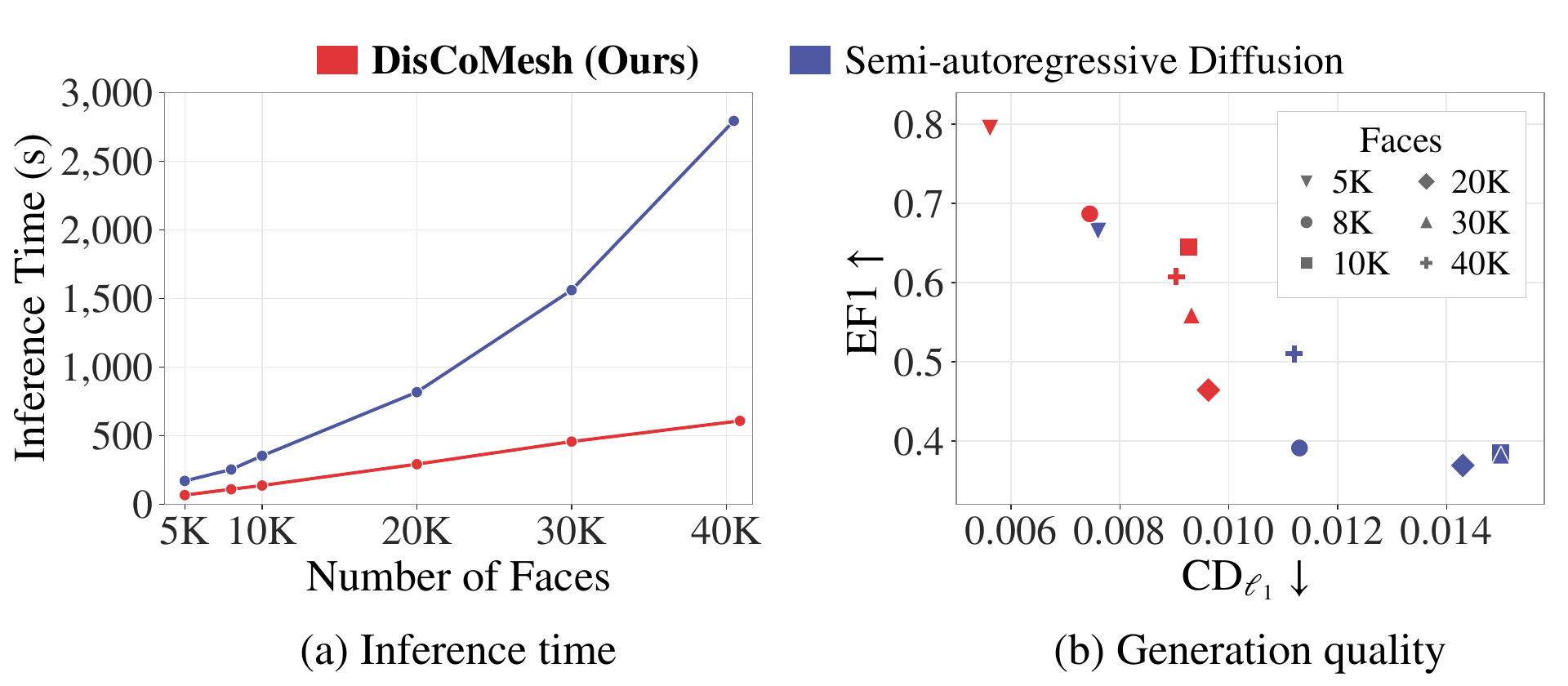}
    \caption{\textbf{Comparison with sequential part generation.}
    (a) Inference time versus face count.
    (b) Generation quality measured by CD$_{\ell_1}$ and EF1.
    Colors denote methods, while marker shapes in (b) distinguish
    face-count ranges.}
    \label{fig:sequential_efficiency}
\end{figure}

We further compare generation quality and inference time across face-count ranges (Fig.~\ref{fig:sequential_efficiency}). DisCoMesh consistently achieves higher generation quality and lower inference latency across the evaluated range, demonstrating clear advantages in both quality and efficiency.

\subsection{Scalability and Attention Efficiency}
\label{sec:scalability_attention}

DisCoMesh scales well when all parts are generated jointly.
It generates a mesh with 43,655 faces across 141 parts in a
single run, leaving substantial memory headroom on an
NVIDIA A800 GPU.
The first example in Fig.~\ref{fig:scene_generation} also shows this capability,
with over 100 parts generated jointly.

To assess the cost of cross-part interaction, we compare
the mean forward latency of a single part-aware sparse
self-attention (PASSA) layer with that of a dense cross-part
attention layer.
Table~\ref{tab:sparse_dense_attention} shows that PASSA
achieves an approximately $2.7\times$--$10.8\times$ speedup
across 5K--40K faces, with larger gains at higher face counts.

\begin{table}[htbp]
\centering
\caption{
Mean forward latency of PASSA and dense cross-part attention,
measured for a single layer on an NVIDIA A800 GPU using BF16.
}
\label{tab:sparse_dense_attention}
\footnotesize
\renewcommand{\arraystretch}{1.1}
\setlength{\tabcolsep}{2pt}
\resizebox{\linewidth}{!}{%
\begin{tabular}{@{}lcccccc@{}}
\toprule
Faces
& 5K & 8K & 10K & 20K & 30K & 40K \\
\midrule
PASSA (ms)
& 14.61 & 27.54 & 35.80 & 86.77 & 150.73 & 216.60 \\
Dense (ms)
& 38.79 & 94.16 & 145.30 & 563.04 & 1266.41 & 2331.55 \\
Speedup
& $2.65\times$
& $3.42\times$
& $4.06\times$
& $6.49\times$
& $8.40\times$
& $10.76\times$ \\
\bottomrule
\end{tabular}%
}
\end{table}

\subsection{Small-Part Reconstruction}

To evaluate how global coordinate quantization affects small geometric components, we quantize each ground-truth mesh in a single global frame at 1,024 levels per axis. We then measure CD$_{\ell_1}$ in the normalized global object frame for both the globally quantized ground-truth parts and the corresponding parts generated by DisCoMesh, using the original unquantized parts as reference. As shown in Table~\ref{tab:small_part_reconstruction}, DisCoMesh achieves lower CD$_{\ell_1}$ across all three relative-size thresholds. This improvement is largest for the smallest parts ($\leq 2\%$), where global quantization retains at most about 20 grid intervals along a part's longest dimension and incurs higher discretization error (0.000387), whereas per-part canonicalization allows DisCoMesh to utilize the full 1,024-level resolution and reduce CD$_{\ell_1}$ to 0.000132.

\begin{table}[htbp]
    \centering
    \small
    \caption{\textbf{Small-part reconstruction.}
    We report CD$_{\ell_1}$ to the original, unquantized ground-truth
    parts. Relative part size is the ratio of the longest bounding-box
    side of a part to that of the full mesh.}
    \label{tab:small_part_reconstruction}
    \begin{tabular}{lccc}
        \toprule
        Method & $\leq 2\%$ & $\leq 5\%$ & $\leq 10\%$ \\
        \midrule
        Globally quantized GT & 0.000387 & 0.000456 & 0.000615 \\
        DisCoMesh & \textbf{0.000132} & \textbf{0.000274} & \textbf{0.000531} \\
        \bottomrule
    \end{tabular}
\end{table}

\subsection{Level-of-Detail Generation}
\label{sec:appendix_lod}

\begin{figure*}[htbp ]
    \centering
    \includegraphics[width=\textwidth]{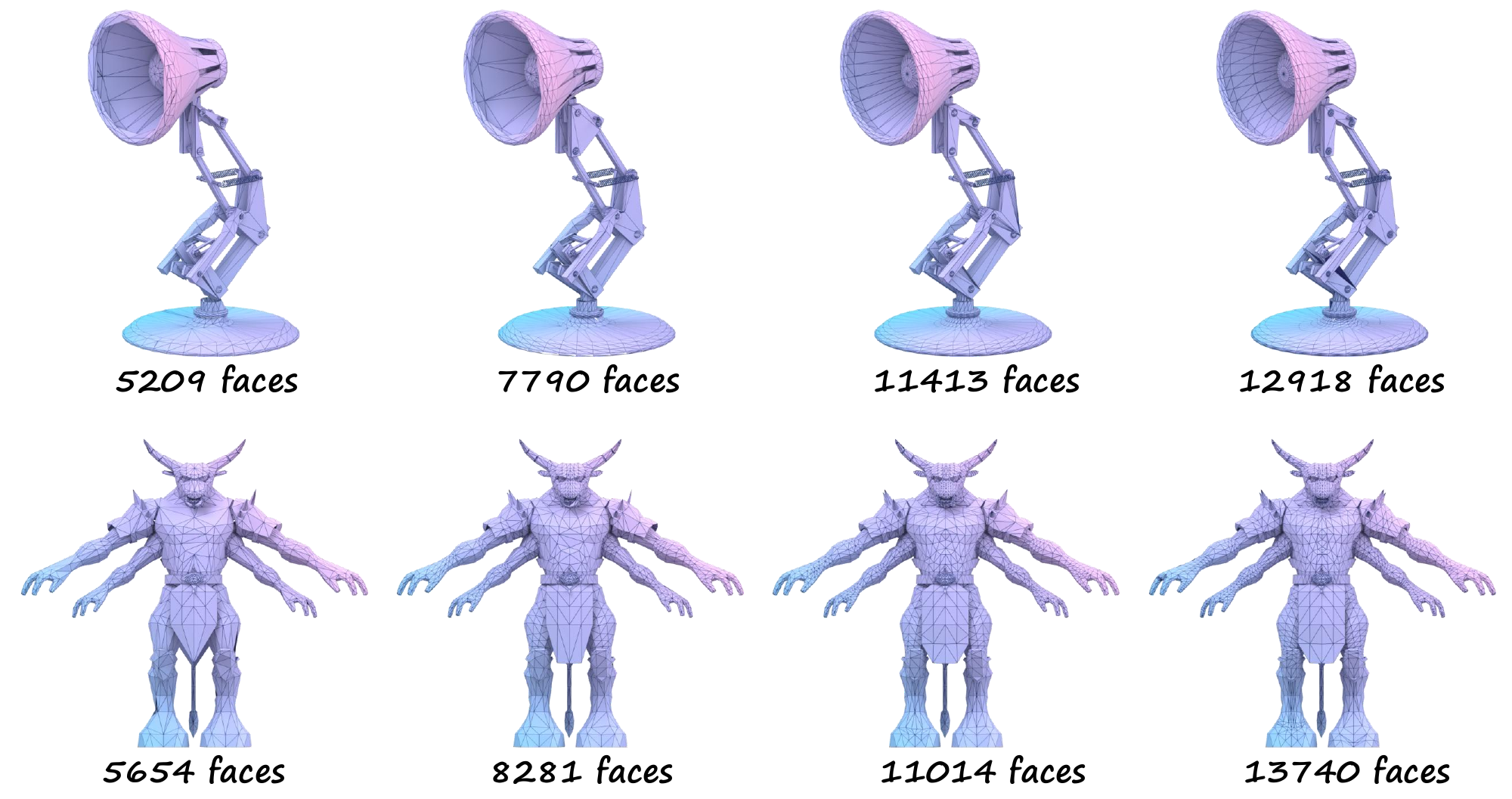}
    \caption{
\textbf{Level-of-detail generation through face-budget control.}
Each row shows the same reference shape generated at four
face-budget levels, preserving the overall shape and fine
geometric details across different face counts.
}
    \label{fig:global_lod}
\end{figure*}

DisCoMesh remains robust to variations in the specified face budget,
preserving both the overall shape and fine geometric details across
different face-count ranges.
This robustness naturally supports level-of-detail generation within
a single model, allowing the same reference shape to be represented
with different numbers of faces while retaining consistent geometry.
The face budget therefore provides flexible control over mesh
complexity for different application requirements.
Fig.~\ref{fig:global_lod} illustrates this capability with two
reference shapes, each generated at four face-budget levels.

\subsection{Robustness to Face Budgets}
\label{sec:face_budget_robustness}

The preceding LOD results demonstrate that DisCoMesh supports
different overall face budgets and corresponding levels of detail.
We further evaluate robustness to different ways of determining
face budgets for individual parts, comparing reference counts,
a geometry-based rule, and a lightweight prediction network. We evaluate on a subset of meshes held out from training, each with over 12K faces.

The geometry-based rule combines point-cloud voxel occupancy
with local normal variation to determine each part's face budget.
The prediction network uses features from a frozen point-cloud
encoder and part bounding boxes, integrating local geometry,
global context, and interactions between parts to predict
their face budgets.
Table~\ref{tab:face_budget_allocation} shows comparable generation
quality across the three strategies, demonstrating that DisCoMesh
is robust to how part face budgets are determined and does not
require reference face counts at inference.

\begin{table}[htbp]
\centering
\caption{
Robustness to different strategies for determining part face budgets.
}
\label{tab:face_budget_allocation}
\footnotesize
\setlength{\tabcolsep}{5pt}
\begin{tabular}{lccc}
\toprule
Face-budget strategy
& $\mathrm{CD}_{\ell_1}\downarrow$
& $\lvert\mathrm{NC}\rvert\uparrow$
& $\mathrm{EF1}\uparrow$ \\
\midrule
Reference face counts
& 0.0082 & 0.889 & 0.676 \\
Geometry-based rule
& 0.0084 & 0.887 & 0.639 \\
Prediction network
& 0.0082 & 0.888 & 0.667 \\
\bottomrule
\end{tabular}
\end{table}

\subsection{Robustness to Segmentation Errors}

\begin{figure}[t]
    \centering
    \includegraphics[width=\linewidth]{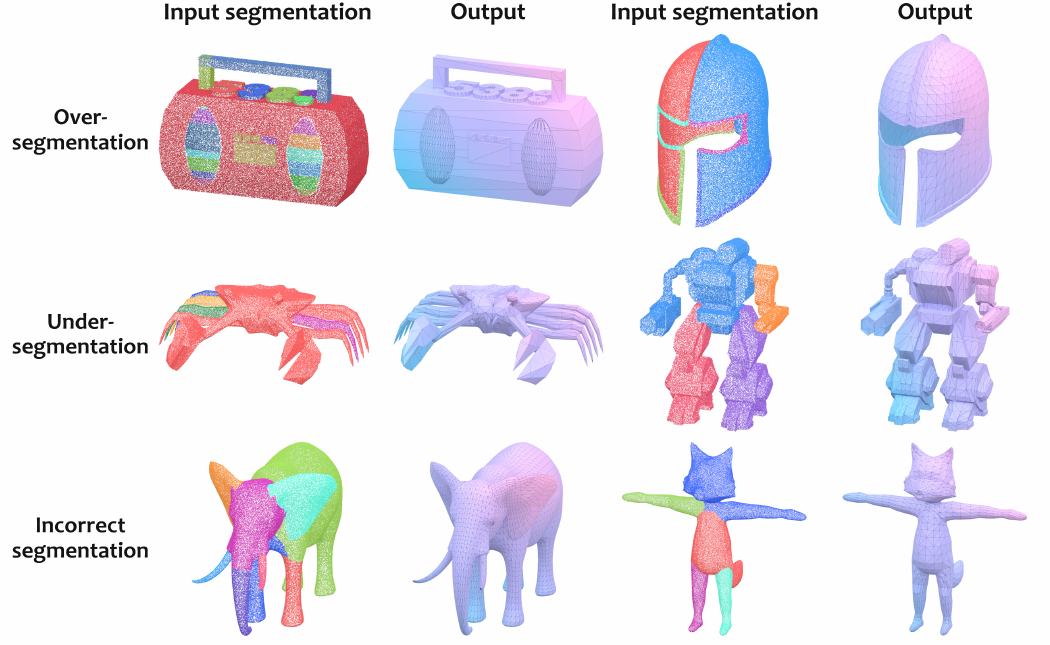}
    \caption{\textbf{Robustness to segmentation errors.}
    From top to bottom, the rows show over-segmentation,
    under-segmentation, and incorrect segmentation.
    In each pair, the left panel shows the segmented reference shape,
    and the right panel shows the artist mesh generated by DisCoMesh.}
    \label{fig:segmentation_robustness}
\end{figure}

To assess robustness to segmentation errors, we test DisCoMesh on
inputs with over-segmentation, under-segmentation, and incorrect
part assignment. Figure~\ref{fig:segmentation_robustness} presents
two examples of each error type, showing that DisCoMesh can generate
coherent artist meshes even when the input part segmentation is
imperfect.

\subsection{Scene Generation}
\label{sec:appendix_scene}

\begin{figure*}[htbp]
    \centering
    \includegraphics[width=0.49\textwidth]{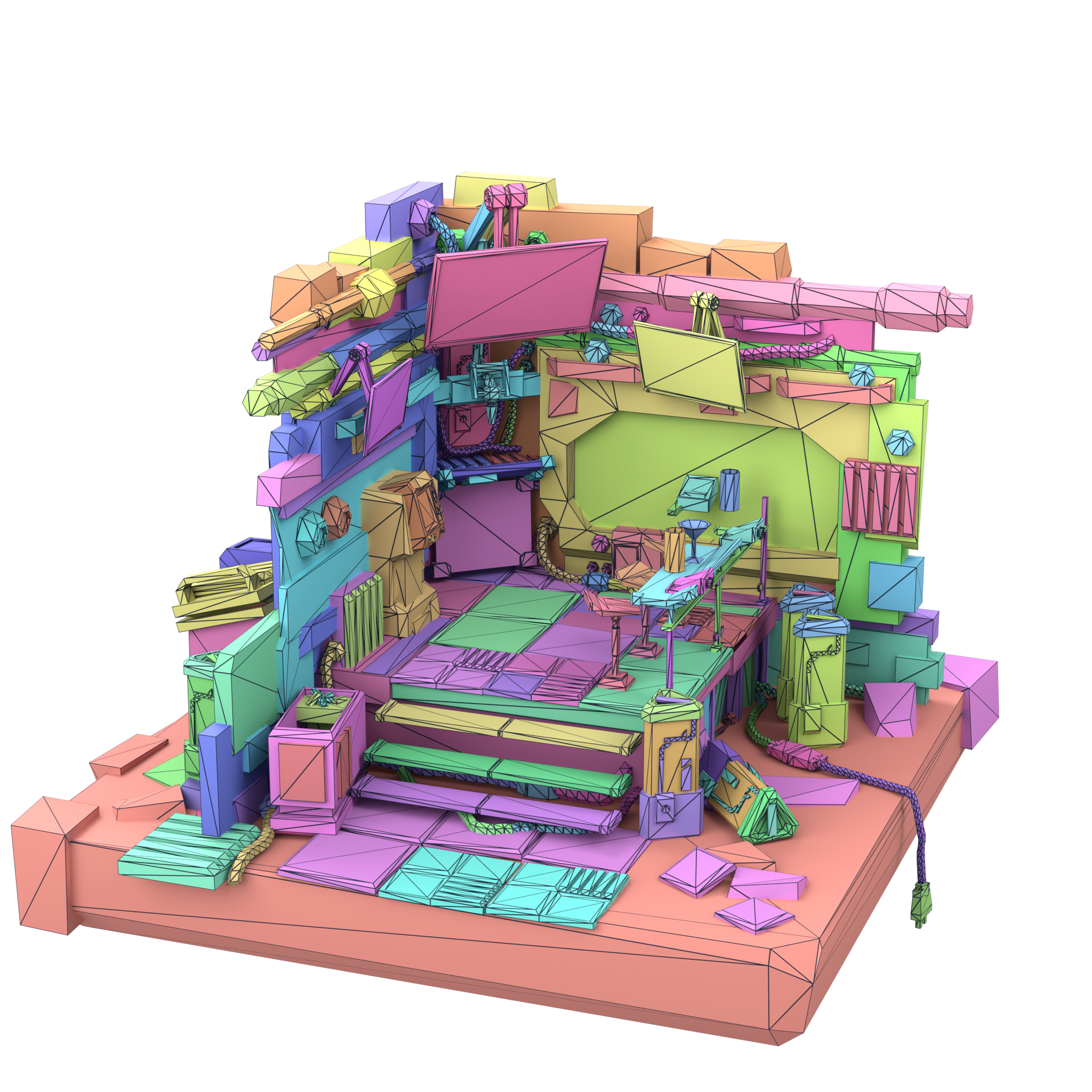}
    \hfill
    \includegraphics[width=0.49\textwidth]{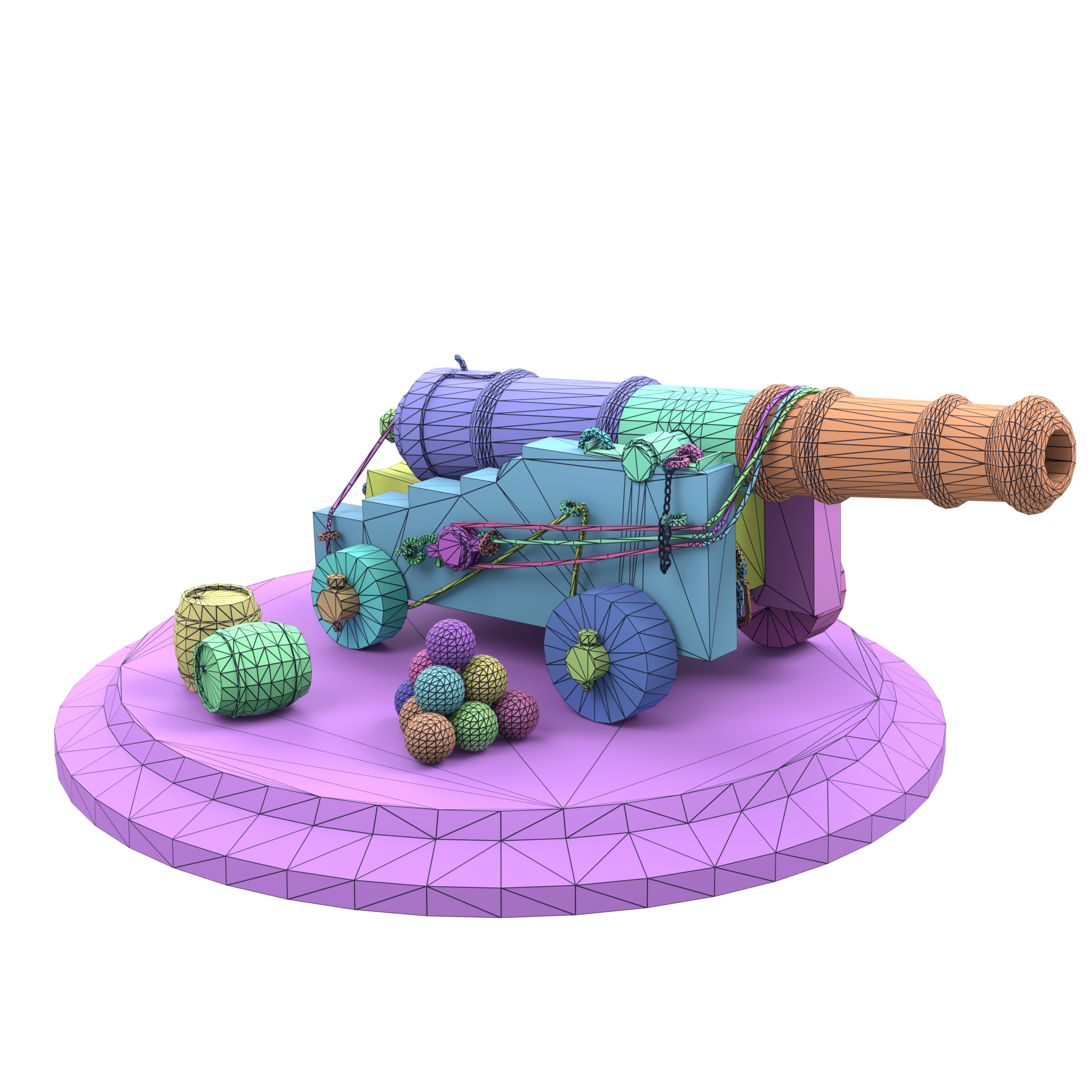}
    \caption{
    \textbf{Scene generation with DisCoMesh.}
Our part-wise framework naturally extends to complete scenes,
enabling simultaneous generation of approximately 100 objects.
    }
    \label{fig:scene_generation}
\end{figure*}

DisCoMesh naturally extends to scene generation by treating individual objects as parts of a complete scene, bringing both asset-level and scene-level generation into a unified part-wise framework. Because complete scenes contain objects of vastly different scales, canonicalizing each object in its own local coordinate frame preserves fine geometric details across both large structures and small props. As illustrated in Fig.~\ref{fig:scene_generation}, DisCoMesh can simultaneously generate approximately 100 objects within a single scene, highlighting its scalability and generalization from individual assets to complex scenes.

\subsection{Diverse Downstream Applications}
\label{sec:appendix_applications}
\begin{figure*}
      \centering
      \includegraphics[width=0.93\textwidth]{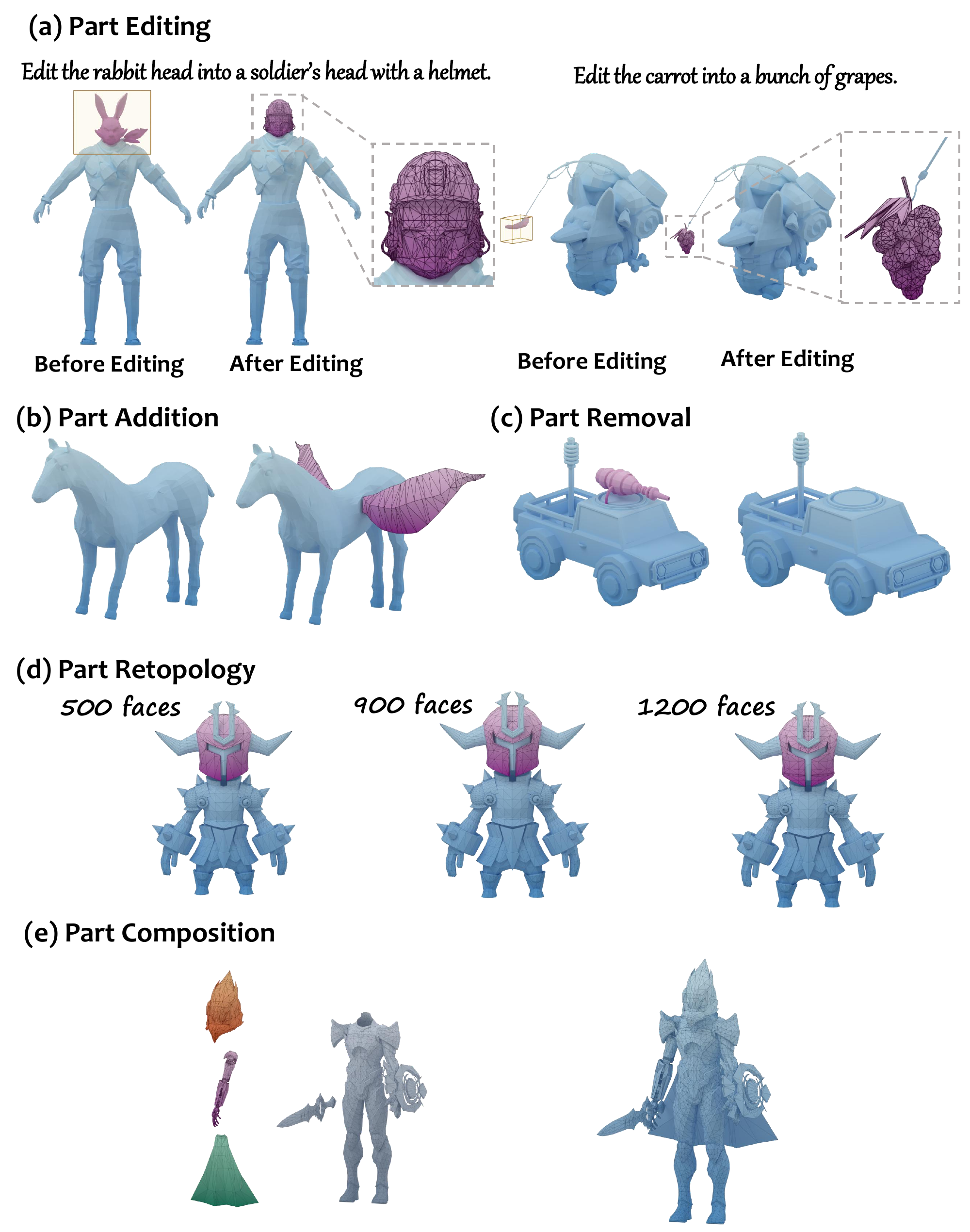}
      \caption{
\textbf{Diverse downstream applications supported by DisCoMesh.}
(a) Part editing regenerates selected components from updated
geometric conditions.
(b) Part addition introduces new components.
(c) Selected components are removed while the remaining mesh
is preserved.
(d) Part-level retopology varies the selected component's
face budget across 500, 900, and 1,200 faces while preserving
the remaining parts.
(e) Part composition combines an incomplete base with parts
from different source objects.
In (a)--(c), each example shows the input on the left and
the result on the right.
Purple highlights the affected parts in (a)--(d);
colors identify source parts in (e).
}
      \label{fig:downstream_applications}
  \end{figure*}

The explicit part-wise representation of DisCoMesh enables
a range of downstream applications through direct manipulation
of individual part sequences.
As shown in Fig.~\ref{fig:downstream_applications},
our framework supports part editing, addition, removal,
part-level retopology, and composition across different source
objects, covering both part-level geometric and topological
editing and structural recombination.

  For part editing, a selected component is regenerated from an updated geometric condition while the remaining parts are preserved and provide object context. Part addition augments an object with newly generated components, whereas part removal directly removes selected components from the representation. Part-level retopology regenerates a target part under a different face budget while keeping the other part sequences
unchanged, enabling local control over mesh complexity. Finally, part composition combines geometric conditions from different objects and simultaneously regenerates the assembled part set as a coherent shape.

\section{Training Details}
\label{sec:appendix_training_details}

\subsection{Implementation Details}
\label{sec:appendix_implementation_details}

Our model contains approximately 1B parameters.
The Hourglass Transformer has a hidden width of 1,536 and
20 blocks across five stages with depths $[2,4,8,4,2]$.
Each block uses 12 attention heads, each with a dimension of 128.
GIM is inserted after PACA in selected Transformer blocks.
We train the model on 32 NVIDIA A800 GPUs with a global
batch size of 256.
The pretrained point-cloud encoder remains frozen throughout
training.

We first pretrain the model on single-object meshes without
semantic decomposition for 10K steps, followed by 4K steps
of multi-part training.
The second stage initializes the backbone from the pretrained
checkpoint and introduces newly initialized GIM parameters.
Within this stage, we first enable bounding-box and global
point-cloud conditioning, followed by sparse inter-part
attention.

We use the AdamW optimizer with a weight decay of $0.01$,
$(\beta_1,\beta_2)=(0.9,0.999)$, and $\epsilon=10^{-8}$.
Both stages use the same learning-rate schedule.
We linearly warm up the learning rate to $10^{-4}$ over
the first 100 steps of each stage and keep it constant
for the remaining steps.

\subsection{Training Objectives}
\label{sec:appendix_training_objectives}

We provide the formulations of the four training objectives.
Following TSSR~\cite{song2025tssr}, we use denoising,
token-confidence, and intra-part connection objectives.
We additionally introduce an inter-part consistency objective
to encourage agreement at shared interfaces across parts.

\paragraph{Denoising Supervision.}
Let $\mathbf{x}$ denote the clean token sequence, and let
$\mathbf{p}^{\mathrm{mask}}$ and $\mathbf{p}^{\mathrm{refine}}$
denote the predicted token distributions during masked prediction
and refinement, respectively.
The denoising loss supervises both passes using cross-entropy:
\begin{equation}
\mathcal{L}_{\mathrm{denoise}}
=
\operatorname{CE}(\mathbf{p}^{\mathrm{mask}}, \mathbf{x})
+
\operatorname{CE}(\mathbf{p}^{\mathrm{refine}}, \mathbf{x}).
\label{eq:appendix_denoise}
\end{equation}
Both terms are averaged over valid coordinate tokens.

\paragraph{Token-Confidence Supervision.}
The confidence predictor estimates token correctness to guide
remasking during inference.
For each token $\hat{x}_n$ obtained by argmax after refinement,
we supervise its predicted confidence using whether it matches
the ground-truth token $x_n$:
\begin{equation}
y_n = \mathbf{1}[\hat{x}_n = x_n],
\qquad
\mathcal{L}_{\mathrm{conf}}
=
\operatorname{BCE}(\mathbf{q}, \mathbf{y}),
\label{eq:appendix_confidence}
\end{equation}
where $\mathbf{q}$ denotes the predicted correctness probabilities,
$\mathbf{y}$ contains the correctness labels, and
$\operatorname{BCE}$ denotes binary cross-entropy averaged
over valid coordinate tokens.

\paragraph{Intra-Part Connection Consistency.}
The face-wise representation contains repeated occurrences
of vertices shared by multiple faces.
We encourage consistent coordinate logits across these occurrences
during masked prediction.
Let $\mathcal{G}$ denote the collection of shared-vertex groups
within individual parts.
For each group $G\in\mathcal{G}$, let $\mathbf{z}_r^a$
denote the predicted logits for occurrence $r$ along axis $a$.
The consensus logits are
\begin{equation}
\overline{\mathbf{z}}_G^a
=
\frac{1}{|G|}
\sum_{r\in G}\mathbf{z}_r^a.
\label{eq:appendix_intra_consensus}
\end{equation}
The intra-part connection loss penalizes deviations from
this consensus:
\begin{equation}
\mathcal{L}_{\mathrm{intra}}
=
\frac{1}{|\mathcal{G}|}
\sum_{G\in\mathcal{G}}
\frac{1}{3|G|}
\sum_{a\in\{x,y,z\}}
\sum_{r\in G}
\lVert\mathbf{z}_r^a-\overline{\mathbf{z}}_G^a\rVert_1.
\label{eq:appendix_intra}
\end{equation}
Each group contains occurrences from the same part.
Cross-part consistency is enforced separately by
$\mathcal{L}_{\mathrm{inter}}$ in the global coordinate system,
as described below.

\paragraph{Inter-Part Consistency.}
To encourage coherent connections across parts, we align
the predicted coordinate distributions of shared interface
vertices.
Since each part predicts coordinates in its own canonical space,
we first map these distributions to a common global coordinate
system.
The following construction is applied separately to masked
prediction and refinement.

For a shared vertex $v$, let $p_{v,i}^{a}(u)$ denote the predicted
probability mass at local bin center $u\in[-1,1]$ along axis
$a\in\{x,y,z\}$ in part $i$.
Using the part's bounding box $\mathbf{B}_i$, we map each local
bin center to its global coordinate while preserving its
probability mass:
\begin{equation}
g = c_i^{a}+\frac{s_i}{2}u,
\qquad
P_{v,i}^{a}(g)=p_{v,i}^{a}(u),
\label{eq:appendix_global_mapping}
\end{equation}
where $c_i^{a}$ is the bounding-box center along axis $a$,
$s_i$ is the cube side length used for canonicalization,
and $P_{v,i}^{a}$ is the resulting discrete distribution over
global coordinates.

For a vertex $v$ shared by parts $i$ and $j$, we measure the
discrepancy between their predicted global coordinate
distributions as
\begin{equation}
d_{v,ij}
=
\sum_{a\in\{x,y,z\}}
W_1(P_{v,i}^{a}, P_{v,j}^{a}),
\label{eq:appendix_inter_distance}
\end{equation}
where $W_1$ denotes the one-dimensional Wasserstein distance.

For each prediction pass, the inter-part consistency loss
averages these discrepancies across shared interface vertices,
encouraging agreement between parts at their interfaces.
The final inter-part objective averages the two passes:
\begin{equation}
\mathcal{L}_{\mathrm{inter}}
=
\frac{
\mathcal{L}_{\mathrm{inter}}^{\mathrm{mask}}
+
\mathcal{L}_{\mathrm{inter}}^{\mathrm{refine}}
}{2}.
\label{eq:appendix_inter}
\end{equation}

\section{Evaluation Details}
\label{sec:appendix_evaluation_details}

\subsection{Evaluation Data}

We evaluate on an artist-mesh test set and a dense-mesh test set.
The artist-mesh test set combines approximately 300 meshes from
our G-Objaverse test split with approximately 700 meshes from
Toys4K~\cite{stojanov2021using}.
We construct the dense-mesh test set using
TRELLIS~\cite{xiang2025structured} to generate approximately
250 meshes from reference images provided in the official
repositories of image-to-3D methods, including TRELLIS,
TRELLIS.2~\cite{xiang2026native}, and Craftsman~\cite{li2025craftsman3d}.

\subsection{Baselines and Settings}
\label{sec:baseline_settings}
We compare DisCoMesh with DeepMesh~\cite{zhao2025deepmesh}, FastMesh~\cite{kim2026fastmesh}, MeshMosaic~\cite{xu2026meshmosaic},
MeshRipple~\cite{Lin_2026_CVPR}, MeshSilksong~\cite{songtopology}, MeshFlow~\cite{li2026meshflow}, TSSR~\cite{song2025tssr}, and LATO.2~\cite{long2026lato2factorized3dmesh}. Pretrained generative models and inference code for SATO~\cite{xu2026sato}, Nexus~\cite{wang2026nexus}, MeshWeaver~\cite{Xu2026meshweaver}, Meshy T2~\cite{xu2026meshyt2fastnative}, PartDiffuser~\cite{yang2026partdiffuser}, and LATO~\cite{zhao2026lato} are not publicly available.
We therefore do not include these methods as baselines.
DisCoMesh uses 50 hybrid sampling steps by default.

\subsection{Metrics and Evaluation Protocol}

\paragraph{Conditioning Inputs.}
All methods are evaluated under shape conditioning.
Each baseline follows the input configuration of its
official implementation, with part-based methods using PartSAM~\cite{zhu2026partsam} to decompose test shapes into semantic parts.

\paragraph{Normalization and Sampling.}
We center the reference bounding box at the origin and
isotropically scale its longest side to one, so that it lies
within $[-0.5,0.5]^3$.
The same transformation is applied to the generated mesh.
We sample 30K points uniformly over the surface of each mesh
using triangle-area-weighted sampling.
Each sampled point inherits the unit normal of its triangle.
For each reference mesh, the same sampled points are used
across methods.

\paragraph{Surface Metrics.}
Let $\mathcal{P}$ and $\mathcal{G}$ denote the sampled point sets
of the generated and reference meshes, respectively.
For a point $\mathbf{u}$ and a nonempty point set $\mathcal{Q}$,
we define the nearest-neighbor distance and correspondence as
\begin{equation}
\begin{gathered}
d(\mathbf{u},\mathcal{Q})
=
\min_{\mathbf{v}\in\mathcal{Q}}
\lVert\mathbf{u}-\mathbf{v}\rVert_2,\\
\pi_{\mathcal{Q}}(\mathbf{u})
=
\operatorname*{arg\,min}_{\mathbf{v}\in\mathcal{Q}}
\lVert\mathbf{u}-\mathbf{v}\rVert_2.
\end{gathered}
\label{eq:appendix_eval_nearest_neighbor}
\end{equation}

The two Chamfer distances sum the directional means:
\begin{equation}
\begin{aligned}
\mathrm{CD}_{\ell_1}
&=
\frac{1}{|\mathcal{P}|}
\sum_{\mathbf{p}\in\mathcal{P}}d(\mathbf{p},\mathcal{G})
+
\frac{1}{|\mathcal{G}|}
\sum_{\mathbf{g}\in\mathcal{G}}d(\mathbf{g},\mathcal{P}),\\
\mathrm{CD}_{\ell_2}
&=
\frac{1}{|\mathcal{P}|}
\sum_{\mathbf{p}\in\mathcal{P}}d(\mathbf{p},\mathcal{G})^2
+
\frac{1}{|\mathcal{G}|}
\sum_{\mathbf{g}\in\mathcal{G}}d(\mathbf{g},\mathcal{P})^2.
\end{aligned}
\label{eq:appendix_eval_chamfer}
\end{equation}
Here, $\mathrm{CD}_{\ell_1}$ uses Euclidean distances, whereas
$\mathrm{CD}_{\ell_2}$ uses squared Euclidean distances.
We report $\mathrm{CD}_{\ell_2}$ multiplied by $10^3$ in the tables.

The Hausdorff distance is the maximum nearest-neighbor distance
over both directions:
\begin{equation}
\mathrm{HD}
=
\max\{
\max_{\mathbf{p}\in\mathcal{P}}d(\mathbf{p},\mathcal{G}),
\max_{\mathbf{g}\in\mathcal{G}}d(\mathbf{g},\mathcal{P})
\}.
\label{eq:appendix_eval_hausdorff}
\end{equation}

Let $\mathbf{n}(\mathbf{u})$ denote the unit normal at a sampled
point $\mathbf{u}$.
Absolute normal consistency averages the two directional
mean absolute normal dot products:
\begin{equation}
\begin{aligned}
\lvert\mathrm{NC}\rvert
={}&
\frac{1}{2|\mathcal{P}|}
\sum_{\mathbf{p}\in\mathcal{P}}
\lvert
\mathbf{n}(\mathbf{p})^\top
\mathbf{n}(\pi_{\mathcal{G}}(\mathbf{p}))
\rvert\\
&+
\frac{1}{2|\mathcal{G}|}
\sum_{\mathbf{g}\in\mathcal{G}}
\lvert
\mathbf{n}(\mathbf{g})^\top
\mathbf{n}(\pi_{\mathcal{P}}(\mathbf{g}))
\rvert.
\end{aligned}
\label{eq:appendix_eval_normal_consistency}
\end{equation}

\paragraph{Edge F-Score.}
We evaluate sharp-edge recovery using EF1 following the
official NMC~\cite{chen2021nmc} implementation.
We independently sample 100K surface points from each mesh.
Sharp-edge points are identified from neighboring sample pairs
whose Euclidean distance is at most $0.004$ and whose absolute
normal dot product is below $0.2$.
All edge thresholds are defined in the same normalized
coordinate frame.

Let $\mathcal{E}_{P}$ and $\mathcal{E}_{G}$ denote the extracted
sharp-edge point sets of the generated and reference meshes.
For nonempty edge sets, edge precision $P_e$ and recall $R_e$
are computed using the matching threshold $\tau_e=0.005$:
\begin{equation}
\begin{aligned}
P_e
&=
\frac{1}{|\mathcal{E}_{P}|}
\sum_{\mathbf{p}\in\mathcal{E}_{P}}
\mathbf{1}[d(\mathbf{p},\mathcal{E}_{G})<\tau_e],\\
R_e
&=
\frac{1}{|\mathcal{E}_{G}|}
\sum_{\mathbf{g}\in\mathcal{E}_{G}}
\mathbf{1}[d(\mathbf{g},\mathcal{E}_{P})<\tau_e].
\end{aligned}
\label{eq:appendix_eval_edge_precision_recall}
\end{equation}
EF1 is their harmonic mean:
\begin{equation}
\mathrm{EF1}
=
\frac{2P_eR_e}{P_e+R_e},
\label{eq:appendix_eval_edge_fscore}
\end{equation}
with $\mathrm{EF1}=0$ when $P_e+R_e=0$.
Empty edge sets are handled following the official NMC implementation.

\paragraph{Inference Time.}
All timing measurements are conducted on a single NVIDIA A800 GPU.
We measure inference time as the elapsed time required to
generate a mesh from the prepared input.
The measurement covers the mesh generation process and excludes
input preparation, mesh repair, and file export.
We apply the same timing scope to all evaluated methods.

\section{Discussion}
\label{app:discussion}

\subsection{Mesh Representation and Parallel Generation}

DisCoMesh adopts the face-wise coordinate representation used in Meshtron~\cite{hao2024meshtron} and TSSR~\cite{song2025tssr}, encoding each triangle with nine coordinate tokens. In this explicit layout, every sequence position holds a fixed, context-independent geometric role corresponding to a specific vertex coordinate within a face. This property is well suited to discrete diffusion: tokens can be corrupted and denoised simultaneously without altering the syntactic structure or semantic role of other tokens in the sequence.

By contrast, compressive tokenizations such as BPT~\cite{weng2025scaling} and DeepMesh~\cite{zhao2025deepmesh} shorten mesh sequences through patch-level vertex reuse and index compression, where decoding vertex positions and face connectivity relies sequentially on preceding tokens. During parallel denoising, masking or revising an early token can invalidate connectivity references and shift the structural interpretation of dependent tokens, leading to cascading geometric errors. The face-wise representation adopted in DisCoMesh avoids these decoding dependencies and supports simultaneous denoising of all face coordinates. Developing more compact face encodings that retain this property is a promising direction for further improving the efficiency of parallel mesh generation.

\subsection{Part-Aware Sparse Attention}
\label{sec:passa_discussion}

Designing cross-part communication in DisCoMesh poses a fundamentally different challenge from sparse attention in autoregressive sequence models, such as Native Sparse Attention (NSA)~\cite{yuan-etal-2025-native} in language modeling and the contextual attention module in MeshRipple~\cite{Lin_2026_CVPR} for autoregressive mesh generation. Those mechanisms operate along a 1D causal sequence to retrieve previously generated context. In contrast, DisCoMesh simultaneously denoises an \emph{unordered set} of semantic parts, where each part is quantized in its own canonical coordinate system. Because per-part canonicalization decouples local vertex tokens from global 3D coordinates and semantic parts lack an inherent 1D ordering, neither local-coordinate token similarity nor 1D sequence locality explicitly encodes spatial adjacency or global structure across parts.

PASSA addresses this representation gap through a non-causal routing mechanism tailored to canonicalized part sets, combining three complementary routes: (1) \textbf{compressed global interaction} provides lightweight, object-wide context across all co-evolving parts; (2) \textbf{spatial neighbor interaction} introduces a 3D geometric inductive bias by selecting adjacent parts via bounding-box proximity (in contrast to 1D sliding windows in NSA); and (3) \textbf{content-adaptive interaction} pairs relevant parts via content affinity regardless of spatial distance, operating at semantic part granularity rather than fixed face-token blocks as in MeshRipple. Combined via learnable per-head gates, PASSA balances global context with fine-grained cross-part communication, as validated by the ablations in Table~3 of the main paper.

\section{Details of the Agentic Editing Workflow}
\label{sec:appendix_agentic_editing}

\paragraph{Agent and editing state.}
We use GPT-5.6 Sol as the underlying model for our editing agent.
Given a selected part, a target bounding box, and a text or image
request, the editing environment maintains an editable target
occupancy and read-only context voxels representing neighboring
parts and their attachment regions.
Both use a $64^3$ grid within the target bounding box.
The agent receives a shared instruction, tool definitions,
the current state summary, and rendered observations, and returns
structured tool calls for execution.

\paragraph{Interactive editing workflow.}
The agent uses \texttt{edit\_voxels} to add or remove target
voxels through coordinate selections or geometric primitives,
then calls \texttt{render\_voxels} to inspect the updated layout
together with its context.
After each rendering, the agent evaluates the current shape
and its attachment to neighboring parts, then decides whether
to revise the voxels or finalize the layout.
This edit--render--evaluate cycle incorporates optional user
feedback or direct voxel edits.
The environment validates tool operations and keeps the context
immutable.
Once the layout is satisfactory, \texttt{finalize\_voxels}
performs attachment-preserving cleanup and validation;
any remaining violations are returned for another editing iteration.
After successful finalization, the agent calls
\texttt{generate\_reference\_mesh} to obtain detailed reference
geometry, followed by \texttt{run\_multipart\_repaint} to regenerate
the selected part with DisCoMesh while preserving the remaining mesh.

\paragraph{Agent instruction summary.}
The shared instruction directs the agent to construct a coarse
part shape that follows the editing request and forms compatible
attachments to neighboring geometry.
The agent must modify only the target occupancy within the
bounding box, keep the context unchanged, maintain target
connectivity, and execute edits through the provided tools.
It evaluates rendered proposals for semantics, scale, orientation,
proportions, and attachment, incorporating user feedback when
available.

\paragraph{Voxel editing and rendering.}
Target and context occupancies are stored as binary NumPy arrays.
Voxel additions and removals use Boolean operations, with SciPy
supporting connected-component analysis.
Finalization preserves attachment anchors, removes non-anchor
target voxels that collide with the context outside the attachment
region, and discards components disconnected from the anchors.
Blender produces fixed multi-view renderings with distinct colors
for the target and context.

\paragraph{Reference geometry generation.}
We use the Stage-2 generation procedure of
TRELLIS~\cite{xiang2025structured} to generate detailed reference
geometry from the finalized voxel layout, conditioned on the text
or image editing request.
The resulting mesh provides geometric guidance for subsequent
DisCoMesh repainting.

\paragraph{Multi-part repainting.}
The reference mesh provides the updated target point-cloud
condition, including attachment anchors, and determines the
target bounding box.
We combine it with the unchanged non-target components and
resample the assembled geometry to update the global point-cloud
condition.
DisCoMesh then corrupts and regenerates only the selected part
sequence, while all other sequences remain uncorrupted and
provide whole-object context.
Editing states, tool calls and outputs, and user feedback are
recorded for inspection and replay.

\end{document}